%% file: main.tex
\documentclass[10pt,twocolumn,letterpaper]{article}

\usepackage[pagenumbers]{cvpr}

\input{preamble}

\definecolor{cvprblue}{rgb}{0.21,0.49,0.74}
\usepackage[pagebackref,breaklinks,colorlinks,allcolors=cvprblue]{hyperref}

\def\confName{CVPR}
\def\confYear{2027}

\title{CanvasDrift: Ultra-High-Resolution Generation with Few-Step Diffusion Models via Cross-Scale Self-Verification}

\author{Yuyao Zhang \qquad Junwei Zhou \qquad Yu-Wing Tai\\
Dartmouth College\\
{\small\url{https://peteryyzhang.github.io/CanvasDrift-Page/}}}

\begin{document}
\makeatletter
\g@addto@macro\@maketitle{%
  \begin{center}
    \includegraphics[width=\textwidth]{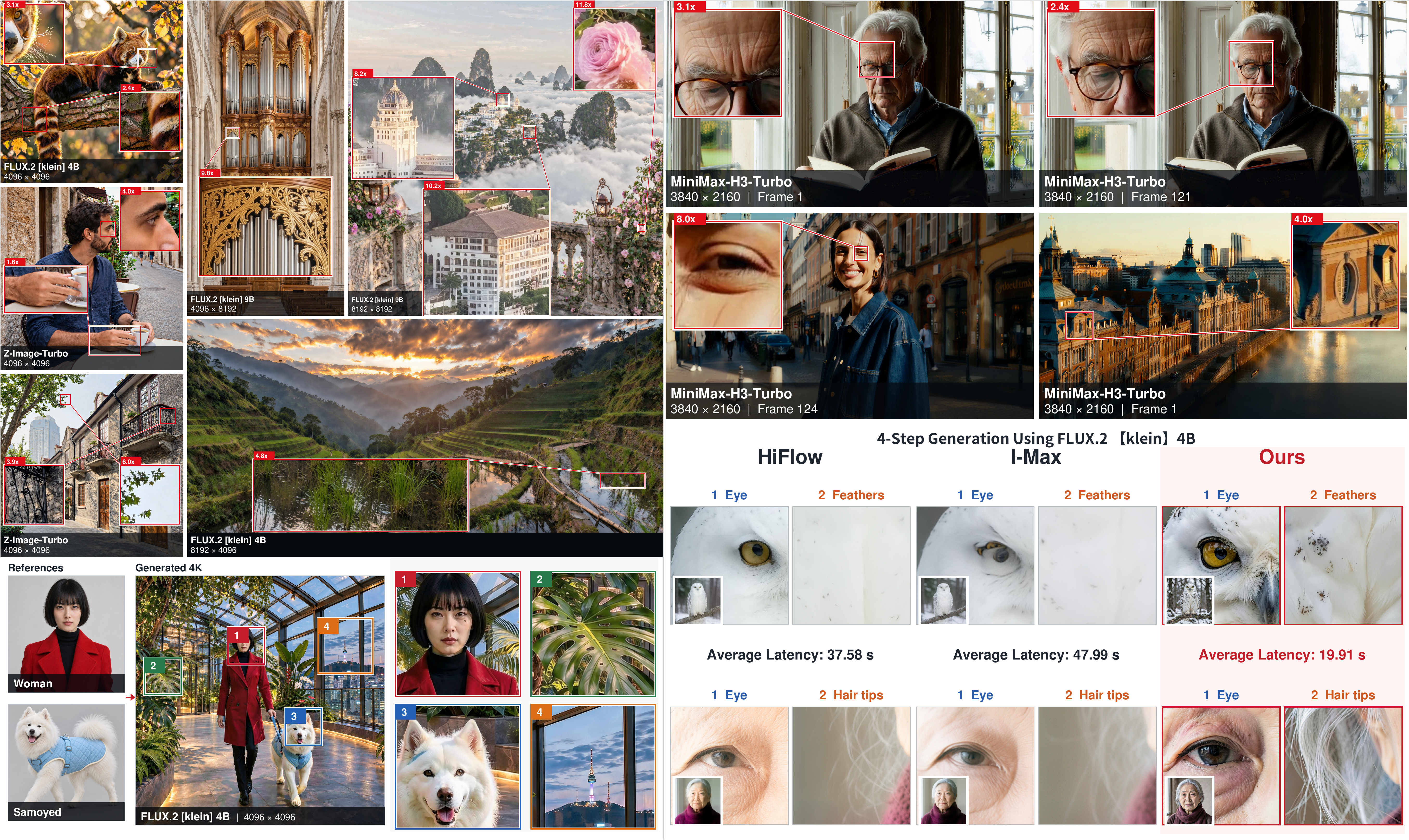}\\
    \vspace{-0.1in}
    \captionof{figure}{\textbf{Ultra-high-resolution results with CanvasDrift.} Left: 4K and 8K images from Z-Image-Turbo and FLUX.2-klein (top) and reference-guided 4K generation (bottom). Right: $3840\times2160$ video with MiniMax-H3-Turbo (top) and a comparison with HiFlow and I-Max on the same 4-step FLUX.2-klein-4B backbone (bottom), where CanvasDrift produces finer detail at lower latency.}
    \label{fig:teaser}
  \end{center}
}
\makeatother
\maketitle
\input{sec/0_abstract_v1}
\input{sec/1_intro_v1}
\input{sec/2_related_work}

\input{sec/method}
\input{sec/4_experiments}

\input{sec/5_conclude}
\FloatBarrier %

\clearpage
\input{sec/llm_usage}

{
    \small
    \bibliographystyle{ieeenat_fullname}
    \bibliography{main}
}

\input{sec/supplementary}

\end{document}

%% file: preamble.tex
\usepackage{microtype}
\usepackage{placeins}
\usepackage{multirow}
\newcommand{\Ds}{\widetilde D}
\newcommand{\Us}{\widetilde U}

%% file: sec/0_abstract_v1.tex
\begin{abstract}
Few-step diffusion models generate images and videos quickly, but their resolution is often limited. High-resolution generation is challenging because the model must preserve the overall scene while producing fine details across a much larger canvas. Existing training-free methods combine predictions at different scales, but often rely on repeated refinement across denoising steps, which few-step models cannot afford. We present \textbf{CanvasDrift}, a training-free framework that resolves conflicts between global structure and local details within each sampling step of a frozen generator. It generates a coarse prediction to capture the overall scene and local predictions on finer grids to recover details. The generator's intermediate features are then used to identify inconsistent local content, which is replaced with coarse-guided predictions. Finally, cross-scale consistency drift updates a shared canvas using the verified predictions rather than simply averaging them. All operations take place in latent space, allowing fine details to follow global semantics without being restricted to the coarse prediction. On the same backbone, CanvasDrift produces more realistic details than competing scaling methods, with the best FID and patch FID and the spectral slope closest to that of real images, while generating a 4K image in about 20 seconds. With only four steps and no training, it is also comparable to native 4K and fine-tuned systems. It also extends to video and reference-guided generation.
\end{abstract}

%% file: sec/1_intro_v1.tex
\vspace{-0.2in}
\section{Introduction}
\label{sec:intro}

Few-step diffusion models make high-quality image and video generation much faster, bringing it closer to interactive use. Distillation and consistency training reduce generation to only a few sampling steps~\cite{yin2024dmd,yin2024dmd2,song2023consistency}. Many such models are now available for both image~\cite{sdxlturboofficial,sd35official,sdxllightningofficial,fluxschnellofficial,sanaofficial,tongyi2025zimageturbo,bfl2026klein} and video generation~\cite{modeltc2026h3turbo,hunyuan15distilledofficial,ltx2distilledofficial}. However, their output resolutions are usually limited. Extending them to higher resolutions often requires costly high-resolution training~\cite{chen2024pixartsigma,ren2024ultrapixel}, followed by another round of distillation, which becomes increasingly difficult as resolution grows~\cite{sauer2024ladd,lin2024sdxllightning}. Training-free scaling offers a more practical alternative by reusing the original generator without further training.

The main challenge in training-free scaling is to preserve global scene structure while generating fine details. Direct high-resolution generation or separate local generation can lose global coherence, producing repeated objects or broken layouts~\cite{he2024scalecrafter,bartal2023multidiffusion,du2024demofusion}. Combining global and local predictions is natural, but they often conflict: global predictions capture scene layout but miss details, while local predictions generate realistic details that may not fit the scene. Existing methods address this in two ways. Cascade methods use low-resolution results to guide high-resolution generation~\cite{du2024imax,bu2025hiflow,zhang2026ultraimagegen}. While preserving the overall layout, this limits the details that can be generated and often requires re-noising and long denoising trajectories to recover them~\cite{bu2025hiflow,meng2022sdedit}. Repeated VAE encoding and decoding also becomes expensive at 4K and beyond. Fusion methods blend predictions across scales~\cite{bartal2023multidiffusion,du2024demofusion,qiu2025freescale}, but blending alone cannot resolve their conflicts, often leaving repeated or inconsistent structures. Efficient attention methods~\cite{zhang2026ultraimagegen,liu2024clear} reduce the cost of each model evaluation but do not address cross-scale conflicts. These approaches rely on repeated refinement, which few-step generators cannot afford. With only a handful of sampling steps, structural errors are also difficult to correct once they emerge.

We argue that cross-scale conflicts should be resolved within each sampling step. A coarse prediction, kept within the generator's pretrained resolution range, provides information about the overall scene, while local predictions on finer grids supply high-resolution details. The key is to identify which local details are compatible with the scene without forcing them to reproduce the coarse prediction. Based on this idea, we introduce \textbf{CanvasDrift}, a training-free framework that coordinates predictions at different scales through a shared latent \emph{canvas}, updated once per sampling step. CanvasDrift first generates coarse and fine proposals through \textbf{Multi-Scale Proposal Generation}. It then applies \textbf{Cross-Scale Self-Verification}, which compares each local proposal with its coarser prediction using the generator's intermediate features. Compatible details are retained, while inconsistent regions, such as a building proposed in open sky, are replaced with coarse-guided predictions. Finally, \textbf{Cross-Scale Consistency Drift} merges the verified proposals into a single canvas update by correcting their remaining differences rather than simply averaging entire predictions. Verification prevents inconsistent details from entering the canvas, while consistency drift helps the accepted predictions form a coherent whole.

CanvasDrift operates entirely in latent space and requires no additional training, low-resolution reference, re-noising, or intermediate VAE decoding. We also adopt progressive generation, which grows the canvas across sampling steps to further reduce computation. As shown in Fig.~\ref{fig:teaser}, CanvasDrift generates high-quality 4K and 8K images across different backbones, produces finer details at lower latency than competing training-free methods, and supports reference-guided image generation and high-resolution video generation. Experiments on FLUX.2-klein-4B show that CanvasDrift generates higher-quality 4K images than competing training-free methods on most metrics, while taking about 20 seconds per image. Its generated images also have frequency spectra closer to those of real photographs, and ablation studies show the importance of both self-verification and consistency drift. We further demonstrate that it extends to other image and video generators, and reference-guided generation.

In summary, our contributions are:
\begin{itemize}
    \item We introduce \textbf{CanvasDrift}, a training-free framework for high-resolution generation with few-step diffusion models. It coordinates global structure and local details through a shared latent canvas, resolving cross-scale conflicts within each sampling step.

    \item We develop cross-scale self-verification to identify local details that are inconsistent with the overall scene, and cross-scale consistency drift to combine verified predictions into a coherent canvas update. Both operate entirely in latent space and require no additional training.

    \item Experiments show that CanvasDrift outperforms existing training-free scaling methods on most quality metrics while generating 4K images in about 20 seconds. We also demonstrate its use with different image and video generators and in reference-guided generation.
\end{itemize}

%% file: sec/2_related_work.tex
\begin{figure*}[h]
    \centering
    \includegraphics[width=\textwidth]{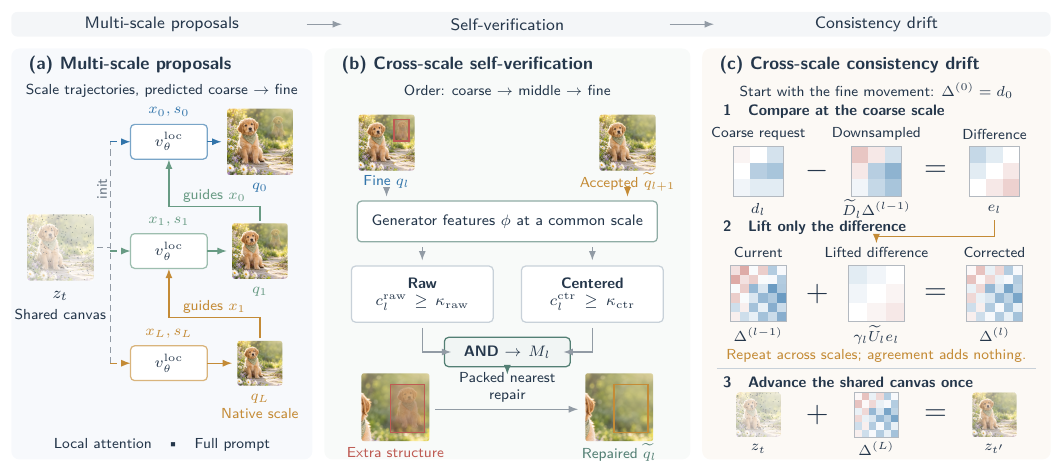}\\
    \vspace{-0.1in}
    \caption{\textbf{Overview of CanvasDrift within one sampling step.} \textbf{(a)} Proposals at several scales are predicted from coarse to fine with local attention, and each accepted proposal guides the next finer one. \textbf{(b)} The generator's own features decide which fine content agrees with its coarser parent; rejected regions are repaired from the parent. \textbf{(c)} The verified proposals are merged into one update of the shared canvas by lifting only the residual disagreement between scales.}
    \vspace{-0.2in}
    \label{fig:method}
\end{figure*}
\section{Related Work}
\label{sec:related}

\noindent\textbf{Diffusion Models and Few-Step Generation.}
Latent diffusion and diffusion transformers established the foundation of modern image synthesis~\cite{rombach2022ldm,peebles2023dit}. Subsequent advances in data, training, and text conditioning have steadily improved fidelity and prompt following~\cite{stability2023sdxl,kolorsofficial,playgroundofficial,stability2024sd3,bfl2024flux1,chen2024pixartsigma,hunyuanditofficial,qwenimageofficial,tongyi2025zimage}, efficient architectures and commercial systems have broadened their use~\cite{sanaofficial,luminaofficial,hidreamofficial,dalle3official,imagenofficial,seedmodelsofficial}, and the same recipe extends to video generation~\cite{cogvideoxofficial,tencent2024hunyuanvideo,wan2025wan22,mochiofficial,ltxofficial,opensoraofficial,stepvideoofficial,cosmosofficial,brooks2024sora,deepmindveo}. These models, however, are trained within a limited range of resolutions.

Distribution matching distillation~\cite{yin2024dmd,yin2024dmd2} and consistency models~\cite{song2023consistency,luo2023lcm} compress sampling into a handful of steps, and distilled checkpoints are now released for many image~\cite{sdxlturboofficial,sd35official,sdxllightningofficial,fluxschnellofficial,sanaofficial,tongyi2025zimageturbo,bfl2026klein} and video generators~\cite{modeltc2026h3turbo,hunyuan15distilledofficial,ltx2distilledofficial}. A distilled model inherits the resolution of its teacher, so increasing the resolution requires high-resolution training followed by another round of distillation. We instead scale existing few-step generators as they are.

\vspace{2mm}

\noindent\textbf{Ultra-High-Resolution Generation.}
Training-based methods fine-tune or redesign models for higher resolutions~\cite{chen2024pixartsigma,ren2024ultrapixel,zhang2025diffusion4k,yu2025urae,ye2025ultraflux}. UltraImageGen~\cite{zhang2026ultraimagegen} trains efficient local attention on low-resolution data and generates through a cascade from an upsampled result, while CLEAR~\cite{liu2024clear} distills full attention into cheaper local attention but still uses SDEdit~\cite{meng2022sdedit} to refine upsampled images. Both require additional training for each base model.

Training-free methods reuse pretrained generators beyond their native resolution, where direct sampling often produces repeated objects and broken layouts~\cite{he2024scalecrafter}. Recent works adapt pretrained networks to larger inputs by enlarging convolutional receptive fields~\cite{he2024scalecrafter}, resizing feature maps~\cite{zhang2023hidiffusion}, separating global and local content~\cite{hajiali2024elasticdiffusion}, or modifying transformer extrapolation~\cite{xue2026hrdit}. Other works~\cite{kim2024diffusehigh,zhang2024frecas,du2024imax,bu2025hiflow}, such as I-Max and HiFlow, use cascade generation, guiding high-resolution synthesis with an upsampled low-resolution result. While preserving coarse scene structure, this guidance can limit the generation of new fine details.
Fusion methods, including MultiDiffusion, DemoFusion, and FreeScale~\cite{bartal2023multidiffusion,du2024demofusion,qiu2025freescale}, blend local or multi-scale predictions but can still produce duplicated subjects~\cite{du2024demofusion}.

These methods target samplers with many steps, allowing scale disagreements to gradually diminish. PixelRush~\cite{lai2026pixelrush} targets fast generation but is designed for one-step models. CanvasDrift instead resolves disagreements within each step of a few-step generator: it verifies fine proposals against a coarse view of the whole scene, then uses consistency drift to merge verified evidence into a single latent canvas. This constrains fine content through semantic consistency rather than pixel-level alignment.

%% file: sec/method.tex
\section{Method}
\label{sec:method}
CanvasDrift scales a frozen few-step generator to ultra-high resolution by resolving cross-scale disagreement within each sampling step, with all scales sharing a single latent canvas (\cref{fig:method}). \Cref{sec:preliminaries} reviews the sampling formulation and how pooling changes the noise level. \Cref{sec:proposals} constructs a coarse proposal of the whole scene and finer local proposals at every step. \Cref{sec:verification} lets the generator judge which fine content the scene supports and repairs the rest. Finally, \Cref{sec:coordination} integrates the verified proposals into a unified canvas update and progressively expands the canvas across sampling steps for improved efficiency.

\subsection{Preliminaries}
\label{sec:preliminaries}
We adopt the linear flow formulation~\cite{liu2022rectifiedflow}, in which a noisy latent at time $t\in[0,1]$ interpolates between clean data $z_0$ and Gaussian noise $\epsilon$:
\begin{equation}
 z_t=(1-t)z_0+t\epsilon,\qquad
 \operatorname{SNR}(t)=\left(\frac{1-t}{t}\right)^2.
 \label{eq:flow}
\end{equation}
Here $t=1$ is pure noise and $t=0$ is clean data. Pooling alters this relation: averaging $a\times a$ independent noise samples reduces their standard deviation by $a$, so a pooled state has an SNR $a^2$ times higher and corresponds to an earlier model time.

Given a prompt $y$, the velocity predictor $v_\theta$ estimates $\epsilon-z_0$. Its clean prediction $q$ and an Euler step to $t'<t$ are
\begin{equation}
 q=z_t-tv_\theta(z_t,t,y),~~~
 z_{t'}=r z_t+(1-r)q,~~~ r=t'/t.
 \label{eq:euler}
\end{equation}
Thus $1-r$ specifies how far the canvas moves toward the clean prediction in one step. A few-step generator has only a handful of such steps, so errors committed early are hard to correct later.

\subsection{Multi-Scale Proposal Generation}
\label{sec:proposals}
At each step, we consider the canvas at scales from the finest $l=0$, at the target resolution, to the coarsest $l=L$, with scale $l$ reduced by $a_l=2^l$ along each spatial axis (\cref{fig:method}a). The coarsest scale lies within the pretrained resolution range and serves as the whole-scene semantic reference; finer scales provide the spatial capacity for detail.

\vspace{2mm}
\noindent\textbf{Local Proposals at Higher Resolutions.}
Finer scales exceed the pretrained resolution. Rather than generating and stitching overlapping windows, we apply local attention to each complete grid: with the same frozen parameters, each visual token attends only to visual tokens within radius $\rho$, while text conditioning remains global. The resulting predictor $v_\theta^{\mathrm{loc}}$ gives each scale a clean proposal
\begin{equation}
 q_l=x_l-s_l\,v_\theta^{\mathrm{loc}}(x_l,s_l,y),
 \label{eq:proposal}
\end{equation}
where $x_l$ is the noisy input of scale $l$ and $s_l$ its model time. Because $\rho$ is fixed in tokens, the same neighborhood covers a larger portion of the scene at coarser scales.

\vspace{2mm}
\noindent\textbf{Coarse-to-Fine Guidance.}
Scales are predicted from coarse to fine, so that each finer scale, whose local attention covers only a small part of the scene, receives more global information from the coarser scales to generate on. Each scale is initialized from the canvas and then keeps its own noisy trajectory; since pooling raises the SNR by $a_l^2$ (\cref{sec:preliminaries}), a coarser scale runs at an earlier model time, $s_l=t/\bigl(a_l(1-t)+t\bigr)$. The coarsest scale has no parent and serves as the reference of the step. Before each finer scale is predicted, its parent $\widetilde q_{l+1}$, accepted earlier in the same step, corrects the input $x_l$: the smoothed difference between the parent and the scale's previous estimate is added to the signal component of $x_l$ with weight $\lambda(1-s_l)$, where $\lambda$ sets the guidance strength; the noise residual is left intact. The correction thus vanishes at pure noise and strengthens as denoising proceeds. The guided proposal is then verified and repaired into $\widetilde q_l$ (\cref{sec:verification}), toward which the scale advances along its trajectory before serving as the parent of the next finer scale. The canvas itself is updated only by drift (\cref{sec:coordination}). The exact guidance and trajectory updates are given in the supplementary material.

\subsection{Cross-Scale Self-Verification}
\label{sec:verification}
A locally plausible detail may conflict with the scene. Combining them can introduce visual inconsistencies into the final image. We therefore verify each region against the global scene before adding fine details to the canvas (\cref{fig:method}b).

\begin{figure}[t]
\centering
\includegraphics[width=\columnwidth]{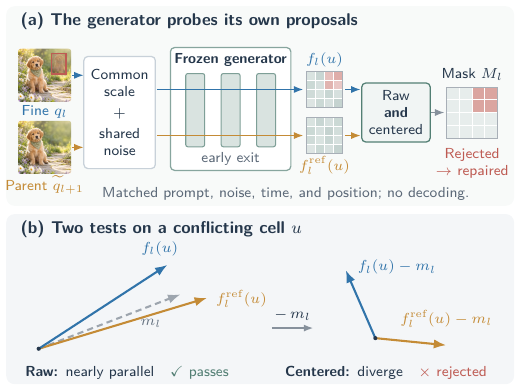}\\
\vspace{-0.1in}
\caption{\textbf{Generator as judge.} \textbf{(a)} A fine proposal and its parent pass through the first blocks of the frozen generator, and their features are compared cell by cell. \textbf{(b)} The raw test alone can miss extra structure hidden by the shared background; subtracting the mean feature $m_l$ reveals it.}
\vspace{-0.15in}
\label{fig:judge}
\end{figure}

\vspace{2mm}
\noindent\textbf{Generator as Judge.}
This decision cannot rely on latent values, since distinct fine structures may look similar after downsampling. External encoders are also unsuitable: RGB encoders such as DINO cannot process latents, while decoding every proposal adds an image-space path at each step. Instead, we use intermediate diffusion features, which encode semantic correspondence~\cite{tang2023dift}, to let the frozen generator judge its own proposals (\cref{fig:judge}). Each fine proposal $q_l$ and its accepted parent $\widetilde q_{l+1}$ are brought to a common scale and passed through the generator's first blocks under the same prompt, noise, and time, producing features $f_l(u)$ and $f_l^{\mathrm{ref}}(u)$ at each cell $u$, without backpropagation or decoding.

A cell is accepted only if it passes two cosine-similarity tests. The raw similarity $c_l^{\mathrm{raw}}(u)$ compares the two features directly and measures overall agreement. It can be dominated by what the whole scene shares: two cells may both resemble the same background while one contains an extra structure. The centered similarity $c_l^{\mathrm{ctr}}(u)$ therefore subtracts the mean reference feature $m_l$ from both features before comparing them, which exposes such local differences. With thresholds $\kappa_{\mathrm{raw}}$ and $\kappa_{\mathrm{ctr}}$, the mask is
\begin{equation}
 M_l(u)=\mathbf1\bigl[c_l^{\mathrm{raw}}(u)\ge\kappa_{\mathrm{raw}}\bigr]\,
        \mathbf1\bigl[c_l^{\mathrm{ctr}}(u)\ge\kappa_{\mathrm{ctr}}\bigr].
 \label{eq:admission}
\end{equation}
The coarsest proposal is not verified. Exact definitions of the two similarities are given in the supplementary material.

\vspace{2mm}
\noindent\textbf{Coarse-Guided Repair.}
Freezing a rejected region would leave it behind as the rest of the canvas denoises. Instead, the accepted parent supplies a replacement:
\begin{equation}
 \widetilde q_l=w_l\odot q_l+(1-w_l)\odot\mathcal R_{l+1\to l}(\widetilde q_{l+1}),
 \label{eq:repair}
\end{equation}
where $w_l\in\{0,1\}$ broadcasts $M_l$ to the token grid, $\widetilde q_L=q_L$, and $\mathcal R$ lifts the parent by nearest-neighbor upsampling on the packed token grid, following Jeong et al.~\cite{jeong2026ralu}. Supported detail is kept exactly as proposed, while unsupported content is replaced as a whole rather than only in its low-frequency appearance. The replacement affects only the current proposal: the scale continues from the repaired estimate, so a rejected region can regain detail in later steps.

\subsection{Cross-Scale Consistency Drift}
\label{sec:coordination}
Verification decides \emph{which} content to trust; drift decides \emph{how} the trusted proposals move the shared canvas $z_t$. A clean proposal cannot simply replace a noisy state midway through sampling. Following \cref{eq:euler}, each repaired proposal instead requests a movement toward the common next time $t'$:
\begin{equation}
 d_l=(1-r)(\widetilde q_l-\Ds_lz_t),\qquad r=t'/t,
 \label{eq:target}
 \vspace{-0.05in}
\end{equation}
where $\Ds_l$ smoothly reduces the canvas to scale $l$. All scales share the ratio $r$ and thus ask the canvas to advance by the same step; in the last one, $r=0$ and the movement reaches the clean proposal.

Averaging these requests would dilute fine detail even where the scales already agree. We instead start from the fine-scale movement, $\Delta^{(0)}=d_0$, and let each coarser scale correct only what remains inconsistent with its own request (\cref{fig:method}c):
\begin{equation}
 \begin{split}
 e_l&=d_l-\Ds_l\Delta^{(l-1)},\quad
 \Delta^{(l)}=\Delta^{(l-1)}+\gamma_l\,\Us_le_l,\\
 z_{t'}&=z_t+\Delta^{(L)},
 \end{split}
 \label{eq:drift}
\end{equation}
for $l=1,\ldots,L$, where $\Us_l$ smoothly lifts a correction back to the canvas and $\gamma_l$ weights scale $l$; the operators and weights are defined in the supplementary material. We call the resulting displacement $\Delta^{(L)}$ the \emph{consistency drift}; it already advances the canvas to $t'$, so no further Euler step follows. If the accumulated movement already satisfies a coarse request, $e_l=0$ and that scale adds nothing; otherwise, it corrects only the remaining discrepancy instead of adding the same coarse content again. Even at the finest resolution, we keep a separate noisy trajectory as the generator's input, while $z_t$ accumulates the shared output, so drift never overwrites the history that later proposals build on.

The coarse scale constrains fine content in semantics rather than in pixels. It is never a regression target for accepted detail: through $e_l$, it corrects only what a coarse grid can resolve, such as layout and low-frequency appearance, whereas cascade methods pull the entire high-resolution state toward an upsampled reference. A hallucinated structure lies largely beyond the reach of this residual, which is why verification must remove it first (\cref{sec:ablations}).

\vspace{2mm}
\noindent\textbf{Progressive Generation.}
\label{sec:progressive}
In the early steps, most fine-scale cells are rejected and replaced by coarse-guided predictions, so computing them at the full target resolution is largely wasted. Progressive generation therefore grows the canvas along the same short trajectory, for example $1\mathrm K\!\to\!2\mathrm K\!\to\!4\mathrm K\!\to\!4\mathrm K$, with guidance, verification, and drift unchanged. Each transition lifts the canvas to the next resolution with the same $\mathcal R$ as in \cref{eq:repair}, and the new resolution joins as the finest scale without re-noising. In the last step, the global structure is already established and verification no longer rejects content, so we skip it and keep only the guidance. We use progressive generation by default in all experiments; further details are given in the supplementary material.

%% file: sec/4_experiments.tex
\section{Experiments}
\label{sec:experiments}

\begin{figure*}[t]
\centering
\includegraphics[width=\textwidth]{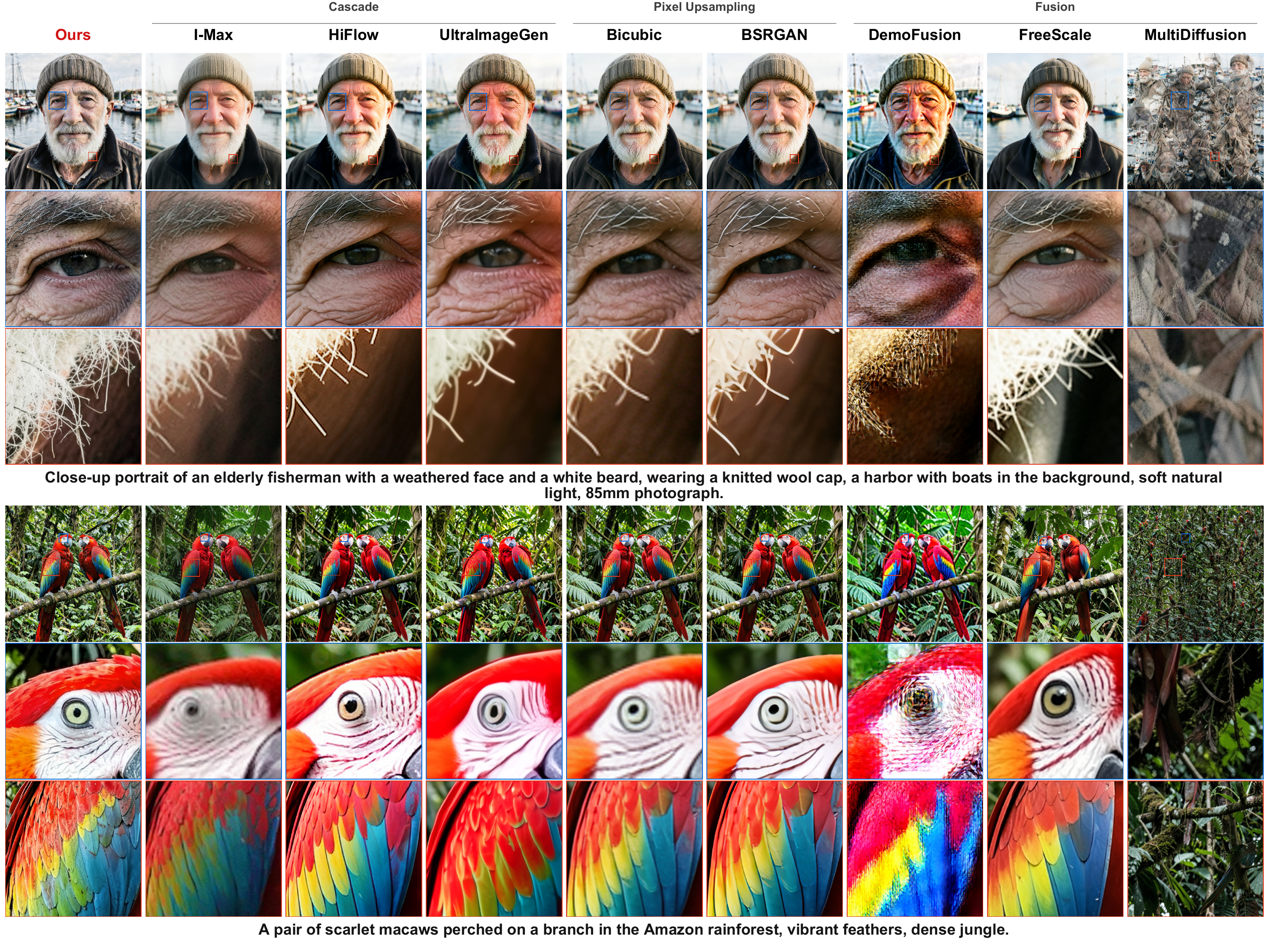}\\
\vspace{-0.15in}
\caption{\textbf{Method-level qualitative comparison on FLUX.2-klein-4B.} Crops of equal size show eye and beard detail (top) and macaw eye and feathers (bottom). Cascade methods and pixel upsampling add little detail beyond the 1K image, and fusion methods show artifacts or repeated subjects, while CanvasDrift resolves fine detail and preserves the composition.}
\vspace{-0.15in}
\label{fig:backbone_comparison}
\end{figure*}

To evaluate the performance of CanvasDrift, we first compare it with state-of-the-art scaling methods on the same few-step backbone. Beyond standard quality metrics, we measure how closely the frequency spectrum of the generated images matches that of real images. Moreover, we compare it with complete ultra-high-resolution generation systems.

\subsection{Experimental Setup}
\label{sec:setup}
\noindent\textbf{Settings.}
All comparisons are conducted at $4096\times4096$. We apply CanvasDrift to two frozen few-step backbones, FLUX.2-klein-4B and FLUX.2-klein-9B~\cite{bfl2026klein}, with the progressive schedule of \cref{sec:progressive}. The \emph{method-level} comparison runs every scaling method on FLUX.2-klein-4B, so that differences can be attributed to the method rather than to the generator. The \emph{system-level} comparison lets each system keep its own backbone and released checkpoint, showing where CanvasDrift stands among complete ultra-high-resolution generators.

\vspace{2mm}
\noindent\textbf{Baselines.}
We compare with six groups of methods: native 4K generators (FLUX 3 Image Klein~\cite{bfl2026flux3imageklein}, SANA~\cite{sanaofficial}); models fine-tuned on ultra-high-resolution data (Diffusion-4K~\cite{zhang2025diffusion4k}, UltraPixel~\cite{ren2024ultrapixel}, URAE~\cite{yu2025urae}, UltraFlux~\cite{ye2025ultraflux}); cascade methods, which refine an upsampled low-resolution result (DiffuseHigh~\cite{kim2024diffusehigh}, FreCaS~\cite{zhang2024frecas}, I-Max~\cite{du2024imax}, HiFlow~\cite{bu2025hiflow}, UltraImageGen~\cite{zhang2026ultraimagegen}); fusion methods, which blend local or multi-scale predictions (MultiDiffusion~\cite{bartal2023multidiffusion}, DemoFusion~\cite{du2024demofusion}, FreeScale~\cite{qiu2025freescale}); efficiency-oriented methods (HiDiffusion~\cite{zhang2023hidiffusion}, CLEAR~\cite{liu2024clear}); and pixel upsampling, which enlarges a 1K image by bicubic interpolation or the super-resolution network BSRGAN~\cite{zhang2021designing}. All configurations are given in the supplementary material.

\vspace{2mm}
\noindent\textbf{Evaluation protocol.}
Each method generates 1,000 images from Aesthetic-4K prompts, with 10,000 real Aesthetic-4K images as the reference set. Following UltraImageGen~\cite{zhang2026ultraimagegen}, we report FID for realism, Inception Score (IS) for quality and diversity, CLIP-IQA for perceptual quality, and CLIP Score for prompt alignment. Since FID and IS downsample the image, we also compute patch FID and patch IS on sixteen non-overlapping $1024\times1024$ crops per image to assess local detail. To assess high-frequency fidelity, we also compute the radially averaged power spectrum and report its log-log slope $\alpha$ and the deviation $|\Delta\alpha|$ from real images; the full spectra are provided in the supplementary material. Latency is measured end to end and averaged over three runs after one warm-up. All experiments run on NVIDIA RTX PRO 6000 GPUs.

\begin{table*}[t]
\centering
\caption{\textbf{Method-level 4K comparison on FLUX.2-klein-4B.} CanvasDrift achieves the best FID, patch FID, and IS, a CLIP-IQA second only to BSRGAN, and a CLIP Score on par with the other methods, while being the fastest method apart from pixel upsampling. Best results are in \textbf{bold} and second best are \underline{underlined}; pixel upsampling is excluded from the latency ranking.}
\label{tab:backbone_comparison}
\vspace{-0.07in}
\scriptsize
\setlength{\tabcolsep}{2pt}
\begin{tabular*}{\textwidth}{@{\extracolsep{\fill}}llrrrrrrr@{}}
\toprule
Type & Method & $\mathrm{CLIP}_{\mathrm{IQA}}\!\uparrow$ & FID$\downarrow$ & $\mathrm{FID}_{\mathrm{patch}}\!\downarrow$ & IS$\uparrow$ & $\mathrm{IS}_{\mathrm{patch}}\!\uparrow$ & $\mathrm{CLIP}_{\mathrm{score}}\!\uparrow$ & Latency (s/image)$\downarrow$ \\
\midrule
\multirow{3}{*}{Cascade} & I-Max & 0.4765 & 48.88 & \underline{21.04} & 17.64 & 16.92 & 0.3408 & 47.99 \\
 & HiFlow & 0.5473 & 54.75 & 21.50 & 15.64 & 13.35 & 0.3377 & 37.58 \\
 & UltraImageGen & 0.4844 & 49.01 & 23.46 & \underline{17.93} & 17.49 & \textbf{0.3433} & \underline{26.16} \\
\midrule
\multirow{3}{*}{Fusion} & MultiDiffusion & 0.5913 & 140.85 & 60.41 & 8.03 & \textbf{19.11} & 0.2796 & 141.13 \\
 & DemoFusion & 0.4652 & 64.14 & 66.32 & 13.58 & 9.29 & 0.3382 & 96.73 \\
 & FreeScale & 0.5742 & 52.38 & 24.71 & 16.67 & 16.53 & 0.3402 & 45.37 \\
\midrule
\multirow{2}{*}{Pixel upsampling} & 1K + bicubic & 0.5129 & \underline{48.80} & 24.88 & 17.77 & \underline{18.19} & 0.3409 & 2.92 \\
 & 1K + BSRGAN & \textbf{0.6075} & 49.00 & 28.86 & 17.77 & 17.51 & \underline{0.3424} & 6.21 \\
\midrule
\shortstack[l]{In-step cross-scale\\self-verification} & \textit{CanvasDrift} & \underline{0.5993} & \textbf{46.37} & \textbf{20.72} & \textbf{18.18} & 17.88 & 0.3421 & \textbf{19.91} \\
\bottomrule
\end{tabular*}
\vspace{-0.2in}
\end{table*}

\subsection{Comparison with State-of-the-Art Methods}
\label{sec:comparison}
\noindent\textbf{Qualitative comparison.}
\Cref{fig:backbone_comparison} compares all methods on the same FLUX.2-klein-4B backbone. The cascade methods I-Max, HiFlow, and UltraImageGen do not produce true 4K detail: their crops differ little from bicubic upsampling of the 1K image, and I-Max is even blurrier, since a few steps are not enough to restore high frequencies. Among the fusion methods, MultiDiffusion repeats subjects across the scene, DemoFusion leaves grainy artifacts, and FreeScale remains blurry. Super-resolution with BSRGAN does not add detail either and introduces unnatural textures. In contrast, CanvasDrift generates richer and more realistic detail while preserving the global composition. Enlarged crops of this figure and a system-level visual comparison are provided in the supplementary material.
\Cref{fig:teaser} presents further results: 8K images of different aspect ratios, additional comparisons with state-of-the-art training-free methods, and the compatibility of CanvasDrift with other tasks, as it transfers directly to video generation and reference-guided generation.

\begin{figure}[t]
\centering
\includegraphics[width=\columnwidth]{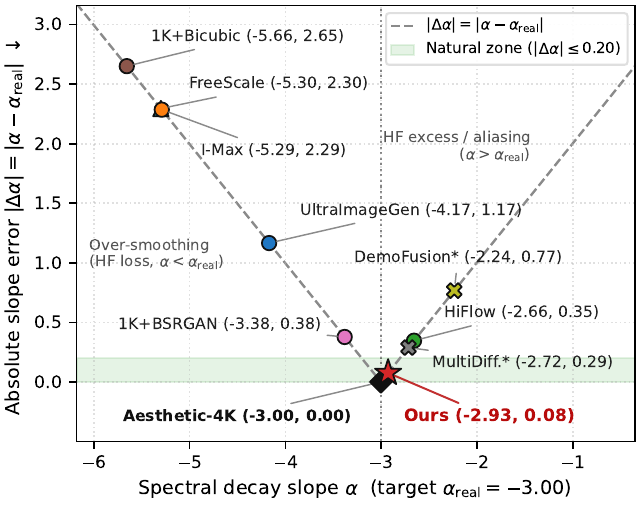}\\
\vspace{-0.1in}
\caption{\textbf{Spectral slope on FLUX.2-klein-4B.} Slope $\alpha$ of the radially averaged power spectrum and its error $|\Delta\alpha|$ with respect to real Aesthetic-4K images, over 100 prompts. Methods on the left branch are over-smoothed, and those on the right carry excess high-frequency energy. Only CanvasDrift lies within $|\Delta\alpha|\le0.2$ (shaded). $^*$Methods with broken layouts.}
\vspace{-0.15in}
\label{fig:flux2_4b_slope_scatter}
\end{figure}

\noindent\textbf{Quantitative comparison.}
\Cref{tab:backbone_comparison} reports the method-level comparison on FLUX.2-klein-4B. CanvasDrift achieves the best FID, patch FID, and IS, indicating that its detail is the closest to real 4K images. Its CLIP-IQA is second only to BSRGAN, whose sharpness comes with unnatural texture (\cref{fig:backbone_comparison}) and the worst patch FID among the cascade and upsampling methods. The CLIP Score of CanvasDrift is on par with the cascade and upsampling methods, showing that the added detail does not compromise semantic accuracy. CanvasDrift is also the fastest method apart from pixel upsampling, at 19.91 seconds per image, because it requires neither intermediate VAE decoding nor denoising at the full 4K resolution in every step. \Cref{fig:flux2_4b_slope_scatter} further compares the spectral slope of each method with that of real images. CanvasDrift is the only method within $0.2$ of the real slope. I-Max, FreeScale, UltraImageGen, and pixel upsampling decay faster and thus lack high-frequency energy, whereas HiFlow, DemoFusion, and MultiDiffusion decay more slowly, indicating excess high-frequency energy consistent with the artifacts in \cref{fig:backbone_comparison}.

\begin{table*}[t]
\centering
\caption{\textbf{System-level 4K comparison.} Each system uses its own backbone and released checkpoint. Although with a four-step backbone and no training, CanvasDrift is on par with the best systems in CLIP-IQA and CLIP Score, is comparable to the native 4K generator FLUX 3 Image Klein in patch FID and IS, and is the fastest apart from pixel upsampling. Best results are in \textbf{bold} and second best are \underline{underlined}; pixel upsampling is excluded from the latency ranking.}
\label{tab:system_comparison}
\vspace{-0.07in}
\scriptsize
\setlength{\tabcolsep}{2pt}
\begin{tabular*}{\textwidth}{@{\extracolsep{\fill}}lllrrrrrrr@{}}
\toprule
Type & System & \shortstack{Model size\\(base steps)} & $\mathrm{CLIP}_{\mathrm{IQA}}\!\uparrow$ & FID$\downarrow$ & $\mathrm{FID}_{\mathrm{patch}}\!\downarrow$ & IS$\uparrow$ & $\mathrm{IS}_{\mathrm{patch}}\!\uparrow$ & $\mathrm{CLIP}_{\mathrm{score}}\!\uparrow$ & Latency (s/image)$\downarrow$ \\
\midrule
\multirow{2}{*}{Native 4K} & FLUX 3 Image Klein & 5.6B (16 steps) & 0.5657 & 49.00 & \textbf{19.03} & 18.16 & \textbf{18.99} & 0.3384 & 177.68 \\
 & SANA & 1.6B (20 steps) & 0.6360 & 51.47 & 29.44 & 17.30 & 17.18 & \textbf{0.3507} & \underline{20.19} \\
\midrule
\multirow{4}{*}{UHR fine-tuned} & Diffusion-4K  & 12B (28 steps) & 0.4259 & 81.59 & 47.30 & 14.81 & 13.61 & 0.3001 & 61.21 \\
 & UltraPixel & 3.6B (20 steps) & 0.5036 & 51.46 & 27.53 & 16.69 & 17.26 & 0.3446 & 136.05 \\
 & URAE  & 12B (28 steps) & 0.6178 & 45.12 & 24.54 & 17.61 & 15.66 & 0.3381 & 519.73 \\
 & UltraFlux  & 12B (28 steps) & 0.6181 & 50.82 & 25.54 & 17.51 & 16.73 & 0.3339 & 60.83 \\
\midrule
\multirow{6}{*}{Cascade} & DiffuseHigh  & 2.6B (50 steps) & 0.5968 & 54.60 & 28.77 & 16.63 & 16.53 & 0.3350 & 163.37 \\
 & FreCaS  & 2.6B (50 steps) & 0.3823 & 142.92 & 126.33 & 8.22 & 8.64 & 0.2960 & 61.63 \\
 & I-Max & 12B (28 steps) & 0.6195 & 47.09 & 25.76 & 16.99 & 16.04 & 0.3388 & 454.71 \\
 & HiFlow & 12B (28 steps) & 0.6231 & 46.32 & 24.99 & 17.63 & 16.97 & 0.3284 & 308.31 \\
 & UltraImageGen (FLUX.1-dev)  & 12B (28 steps) & \underline{0.6370} & \underline{44.88} & 24.23 & 17.72 & 16.82 & 0.3409 & 167.37 \\
 & UltraImageGen (FLUX.2-klein-9B)  & 9B (4 steps) & 0.5847 & \textbf{41.10} & 23.46 & \underline{18.55} & \underline{18.87} & \underline{0.3447} & 39.24 \\
\midrule
\multirow{2}{*}{Fusion} & DemoFusion  & 2.6B (50 steps) & 0.6210 & 50.15 & 26.03 & 16.71 & 16.45 & 0.3363 & 595.34 \\
 & FreeScale & 2.6B (50 steps) & 0.5994 & 53.27 & 27.94 & 17.08 & 16.85 & 0.3356 & 226.93 \\
\midrule
\multirow{3}{*}{Efficiency-oriented} & HiDiffusion & 2.6B (50 steps) & 0.5633 & 63.15 & 41.21 & 13.86 & 11.82 & 0.3170 & 64.47 \\
 & CLEAR (direct 4K)  & 12B (28 steps) & 0.6298 & 87.82 & 47.38 & 14.60 & 15.06 & 0.3073 & 212.57 \\
 & CLEAR + SDEdit  & 12B (28 steps) & 0.5944 & 59.08 & 34.20 & 17.34 & 17.41 & 0.3398 & 150.59 \\
\midrule
Pixel upsampling & FLUX.1-dev + BSRGAN & 12B (28 steps) & \textbf{0.6412} & 51.71 & 31.12 & 17.45 & 14.94 & 0.3371 & 14.53 \\
\midrule
\multirow{2}{*}{\shortstack[l]{In-step cross-scale\\self-verification}} & \textit{CanvasDrift (FLUX.2-klein-9B)} & 9B (4 steps) & 0.6257 & 49.87 & \underline{19.19} & \textbf{19.17} & 18.71 & 0.3439 & 34.69 \\
 & \textit{CanvasDrift (FLUX.2-klein-4B)} & 4B (4 steps) & 0.5993 & 46.37 & 20.72 & 18.18 & 17.88 & 0.3421 & \textbf{19.91} \\
\bottomrule
\end{tabular*}
\vspace{-0.2in}
\end{table*}

\Cref{tab:system_comparison} compares complete ultra-high-resolution systems. Although it uses a four-step backbone without any training, CanvasDrift is on par with the best systems in CLIP-IQA and CLIP Score even against models with many more sampling steps. Its patch FID and IS are comparable to those of FLUX 3 Image Klein, a native 4K generator, which confirms the realism of its detail. CanvasDrift is also the most efficient: on FLUX.2-klein-4B it takes 19.91 seconds per image, about nine times faster than FLUX 3 Image Klein, and only pixel upsampling is faster.

\begin{figure}[t]
\centering
\includegraphics[width=\columnwidth]{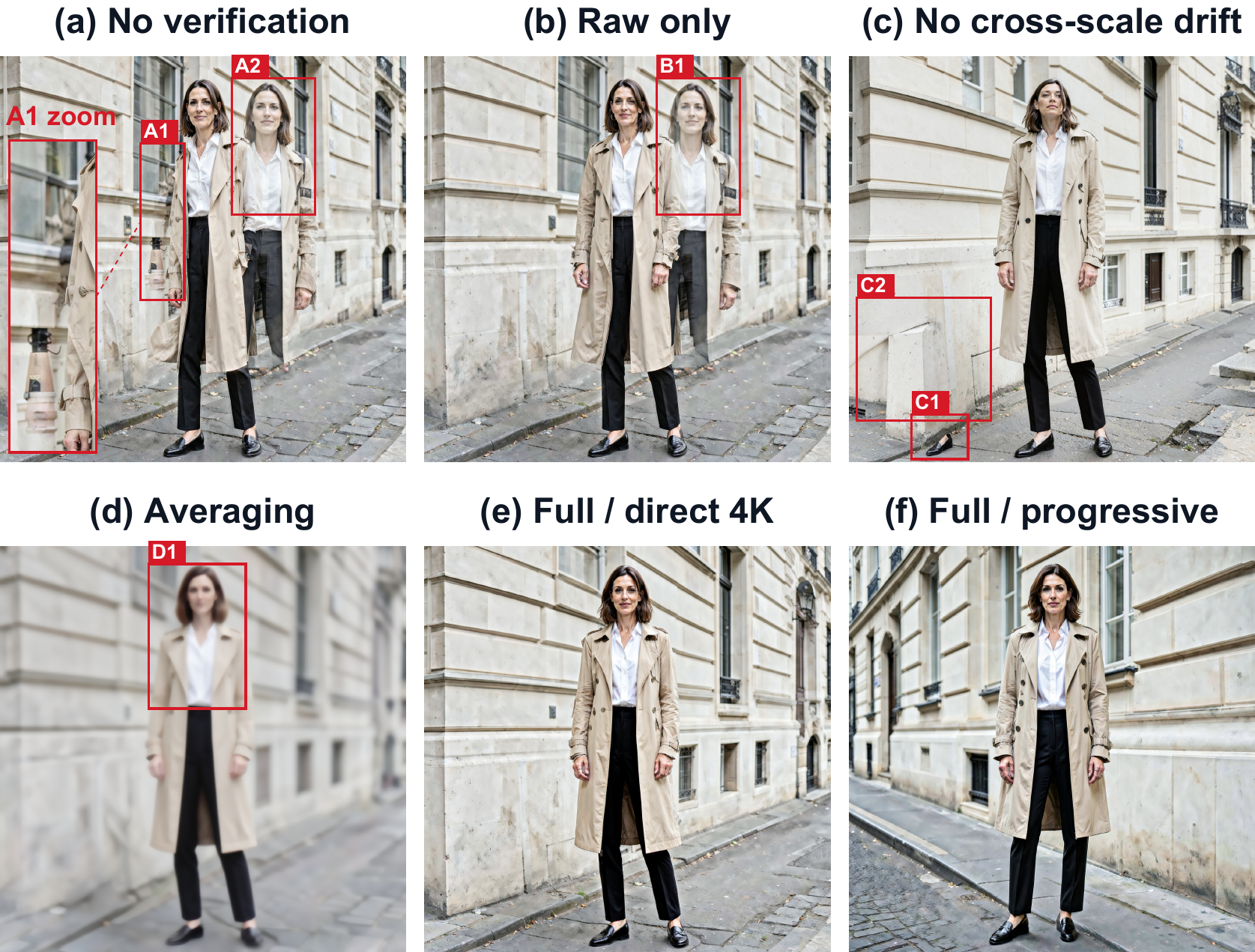}\\
\vspace{-0.1in}
\caption{\textbf{Component ablation.} Removing verification (a), the centered test (b), or drift (c), or replacing drift with averaging (d), introduces the errors or blurriness marked in red. The full model avoids them with both direct (e) and progressive (f) generation.}
\vspace{-0.15in}
\label{fig:paris_ablation}
\end{figure}

\section{Ablation and Analysis}
\label{sec:ablations}
\noindent\textbf{Components.}
 \Cref{fig:paris_ablation} removes one component at a time. Without verification, every fine proposal enters the canvas, leaving a ghost at the shoulder (A1) and a repeated person (A2) that drift alone cannot remove. With the raw test alone, the ghost disappears but the repeated person remains (B1), since the shared background makes the two features look alike; the centered test exposes the difference. Without drift, the canvas follows the fine scale alone and shows a detached shoe (C1) and broken wall geometry (C2). Averaging the proposals of all scales instead of drifting loses facial and clothing detail (D1), as smooth coarse predictions are mixed into the whole fine target. The full model avoids these failures with both direct and progressive generation. Quantitative results for these variants are provided in the supplementary material.

\noindent\textbf{Judge layer.}
We ask which layer of the generator best separates structural changes from appearance changes. On native 1K images of FLUX.2-klein-4B, we apply a structural edit (an inserted object or a layout shift) and an appearance edit (a change of color or texture, or a small shift in position), and measure how often the structural edit changes the centered features more (\cref{tab:judge_feature_depth}). The two edits are matched either in RGB, with equal mean squared change in pixels, or in latent space, with equal perturbation norm. The fifth double-stream block (D4) scores 97.0\% with latent matching. The fifth single-stream block (S4) raises the RGB-matched score from 88.5\% to 94.1\% but costs $1.79\times$ as much, and the deeper S9 and S19 cost more while scoring lower. We therefore use D4. Details are in the supplementary material.

\begin{table}[t]
\centering
\caption{\textbf{Effect of judge feature depth.} Percentage of cases where a structural edit changes the feature more than an appearance edit of equal magnitude in RGB or in latent space. D/S denote double/single-stream blocks.}
\label{tab:judge_feature_depth}
\vspace{-0.07in}
\small
\setlength{\tabcolsep}{3pt}
\begin{tabular}{lrrr}
\toprule
Layer & RGB-matched $\uparrow$ & Equal latent $\uparrow$ & Time $\downarrow$ \\
\midrule
D0 (layer 1) & 85.2\% & 69.6\% & 69.6\,ms \\
D2 (layer 3) & 85.2\% & 82.8\% & 165.9\,ms \\
\textbf{D4 (layer 5, ours)} & 88.5\% & \textbf{97.0\%} & 289.4\,ms \\
S4 (layer 10) & \textbf{94.1\%} & \textbf{97.0\%} & 518.6\,ms \\
S9 (layer 15) & 80.7\% & 77.2\% & 770.3\,ms \\
S19 (layer 25) & 82.8\% & 74.4\% & 1274.6\,ms \\
\bottomrule
\end{tabular}
\vspace{-0.2in}
\end{table}

\vspace{1mm}
\noindent\textbf{Runtime analysis.}
\Cref{tab:runtime_breakdown} breaks down the latency. The VAE decoding alone takes about a quarter of the runtime, which is why CanvasDrift avoids passing through the VAE during generation. Verification and repair, including the drift, take only $2.2\%$, so self-verification comes at little cost.

\begin{table}[t]
\centering
\caption{\textbf{Runtime breakdown at 4K on FLUX.2-klein-4B.} Verification and repair account for only $2.2\%$ of the runtime, while the final VAE decoding takes a quarter.}
\label{tab:runtime_breakdown}
\vspace{-0.07in}
\small
\setlength{\tabcolsep}{6pt}
\begin{tabular}{lrr}
\toprule
Component & Time (s) & Share (\%) \\
\midrule
Proposal generation and guidance & 10.64 & 53.5 \\
Final VAE decoding & 5.02 & 25.2 \\
Model offloading & 3.09 & 15.6 \\
Verification and repair & 0.44 & 2.2 \\
Text encoding and other & 0.70 & 3.5 \\
\bottomrule
\end{tabular}
\vspace{-0.2in}
\end{table}

\vspace{2mm}
\noindent\textbf{Limitations.}
As a training-free framework, CanvasDrift relies on the frozen backbone's predictions. Consequently, errors in the coarse prediction, such as an incorrect global layout, may persist because the coarsest scale is not verified.

%% file: sec/5_conclude.tex
\section{Conclusion}
\label{sec:conclusion}

We presented CanvasDrift, a training-free framework for ultra-high-resolution generation with frozen few-step generators. Since such generators cannot afford repeated refinement across denoising steps, CanvasDrift resolves the conflicts between global structure and local detail within each sampling step: proposals at multiple scales are verified against the coarser ones, and only consistent detail is written to a shared latent canvas through consistency drift. On the same backbone, it produces more realistic details than other scaling methods, with the best FID and patch FID and the spectral slope closest to that of real images, in about 20 seconds per 4K image. It also extends to video and reference-guided generation.

%% file: sec/llm_usage.tex
\section*{LLM Usage Statement}
LLMs (ChatGPT and Claude) were used to assist with manuscript preparation, including grammar checking, language editing, and improving the clarity and organization of the text, as well as with implementing and debugging the experiment and visualization code. All experiments were designed by the authors, and LLMs only helped monitor their execution. No results or figures were generated by LLMs, except for the illustrative images in \cref{fig:method,fig:judge}, which were generated and then refined by the authors over multiple rounds of editing. These images are schematic illustrations rather than experimental results. The authors reviewed and verified all content and take full responsibility for the paper.

%% file: sec/supplementary.tex
\clearpage
\appendix
\maketitlesupplementary

\newcommand{\supptocsec}[1]{\par\vspace{0.4em}\noindent\textbf{\ref{#1}\quad\nameref{#1}}\hfill\textbf{\pageref{#1}}}
\newcommand{\supptocsub}[1]{\par\noindent\hspace{1.5em}\ref{#1}\quad\nameref{#1}\dotfill\pageref{#1}}
\noindent\textbf{\large Contents}\par\vspace{0.2em}
{\small
\supptocsec{app:results}
\supptocsub{app:detail_comparison}
\supptocsub{app:system_comparison}
\supptocsub{app:spectral}
\supptocsub{app:component_ablation}
\supptocsub{app:judge_feature_depth}
\supptocsub{app:more_results_4k}
\supptocsec{app:baselines}
\supptocsec{app:implementation}
\supptocsub{app:guidance}
\supptocsub{app:verification}
\supptocsub{app:drift}
\supptocsub{app:progressive}
\par}
\vspace{1em}

\section{Additional Results}
\label{app:results}

\subsection{Enlarged Detail Comparison}
\label{app:detail_comparison}
\begin{figure*}[p]
\centering
\includegraphics[width=\textwidth,height=.82\textheight,keepaspectratio]{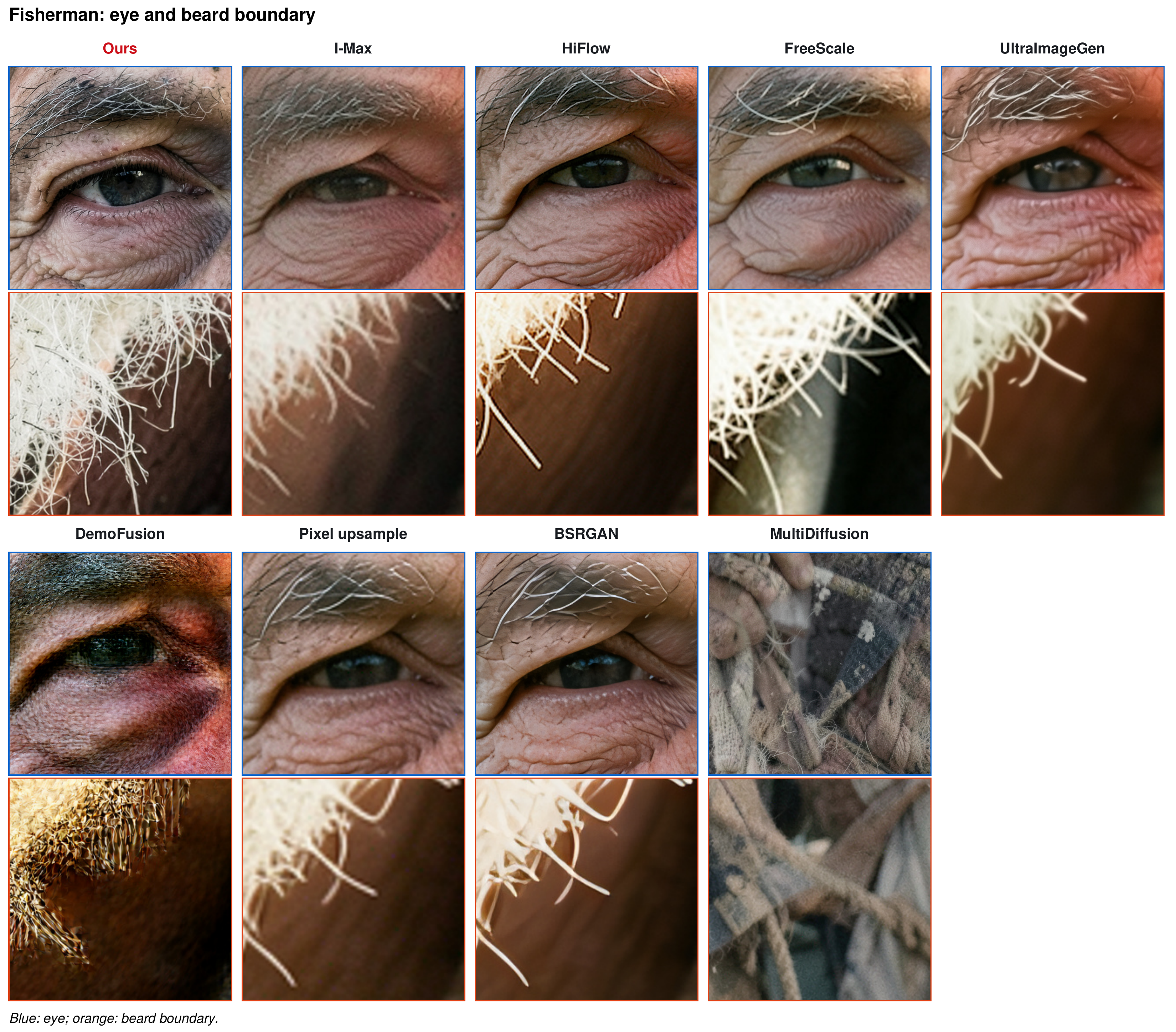}
\caption{\textbf{Enlarged fisherman details.} Eye crops (top) and beard crops (bottom) of Fig.~4 of the main paper.}
\label{fig:app_detail_fisherman}
\end{figure*}

\begin{figure*}[p]
\centering
\includegraphics[width=\textwidth,height=.82\textheight,keepaspectratio]{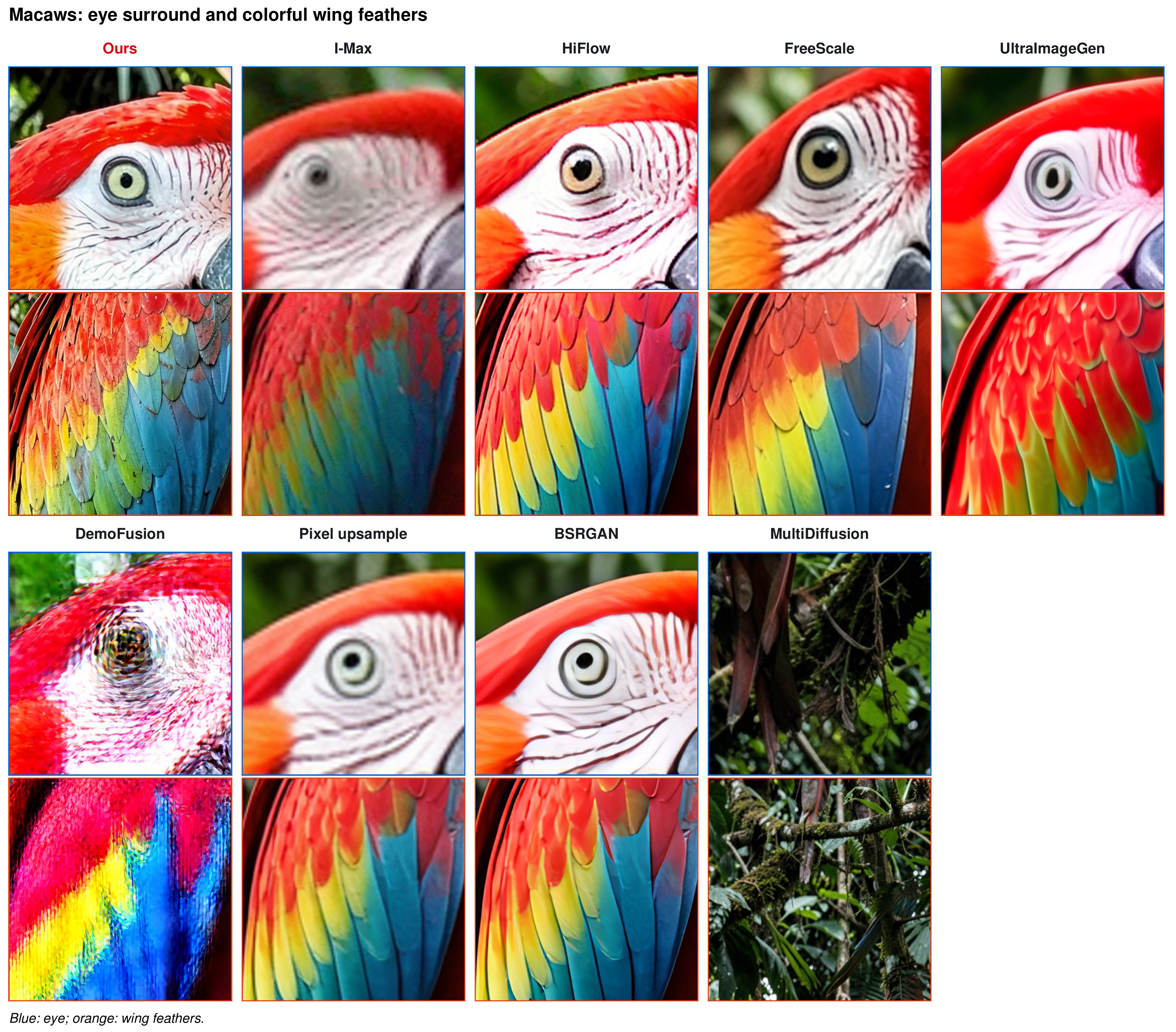}
\caption{\textbf{Enlarged macaw details.} Eye crops (top) and feather crops (bottom) of Fig.~4 of the main paper.}
\label{fig:app_detail_macaws}
\end{figure*}

\Cref{fig:app_detail_fisherman,fig:app_detail_macaws} enlarge the crops of Fig.~4 of the main paper.


\subsection{System-Level Visual Comparison}
\label{app:system_comparison}
\begin{figure*}[p]
\centering
\includegraphics[page=1,width=\textwidth,height=.94\textheight,keepaspectratio]{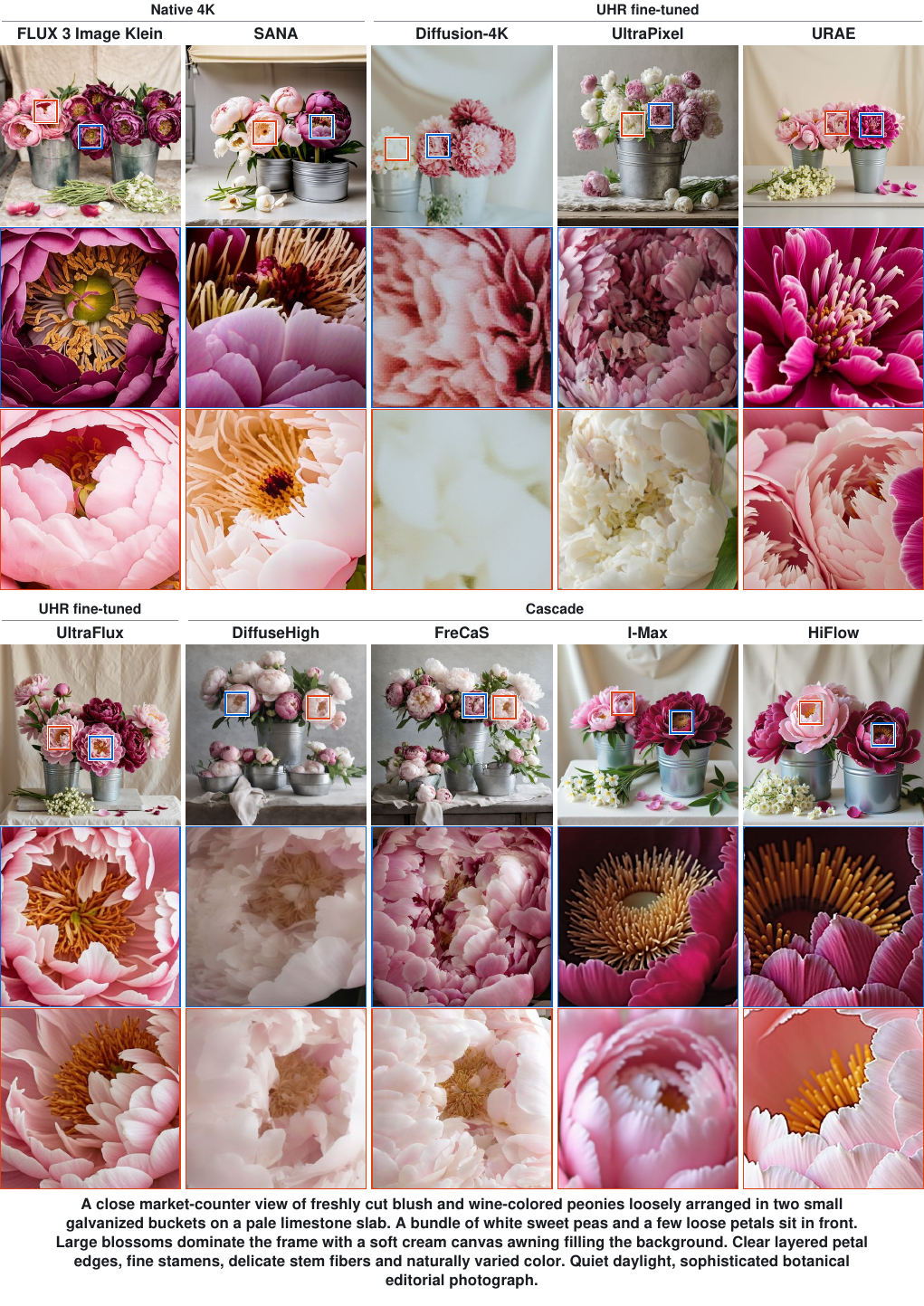}
\caption{\textbf{System-level comparison, peony stall (1/2).} Systems 1--10 of Tab.~2 of the main paper.}
\label{fig:app_system_peony_a}
\end{figure*}

\Cref{fig:app_system_peony_a,fig:app_system_peony_b,fig:app_system_market_a,fig:app_system_market_b,fig:app_system_cave_a,fig:app_system_cave_b} compare all 20 systems of Tab.~2 of the main paper on three prompts.
Each system shows the full image above two $512\times512$ crops. Blue and orange mark a peony center and pale petals in the peony stall, pale and red petals in the courtyard flower market, and ice formations and the climber in the ice cave, respectively.

\begin{figure*}[p]
\centering
\includegraphics[page=2,width=\textwidth,height=.94\textheight,keepaspectratio]{figures/system_comparison.pdf}
\caption{\textbf{System-level comparison, peony stall (2/2).} Systems 11--20.}
\label{fig:app_system_peony_b}
\end{figure*}
\begin{figure*}[p]
\centering
\includegraphics[page=3,width=\textwidth,height=.94\textheight,keepaspectratio]{figures/system_comparison.pdf}
\caption{\textbf{System-level comparison, courtyard flower market (1/2).} Systems 1--10.}
\label{fig:app_system_market_a}
\end{figure*}
\begin{figure*}[p]
\centering
\includegraphics[page=4,width=\textwidth,height=.94\textheight,keepaspectratio]{figures/system_comparison.pdf}
\caption{\textbf{System-level comparison, courtyard flower market (2/2).} Systems 11--20.}
\label{fig:app_system_market_b}
\end{figure*}
\begin{figure*}[p]
\centering
\includegraphics[page=5,width=\textwidth,height=.94\textheight,keepaspectratio]{figures/system_comparison.pdf}
\caption{\textbf{System-level comparison, ice cave (1/2).} Systems 1--10.}
\label{fig:app_system_cave_a}
\end{figure*}
\begin{figure*}[p]
\centering
\includegraphics[page=6,width=\textwidth,height=.94\textheight,keepaspectratio]{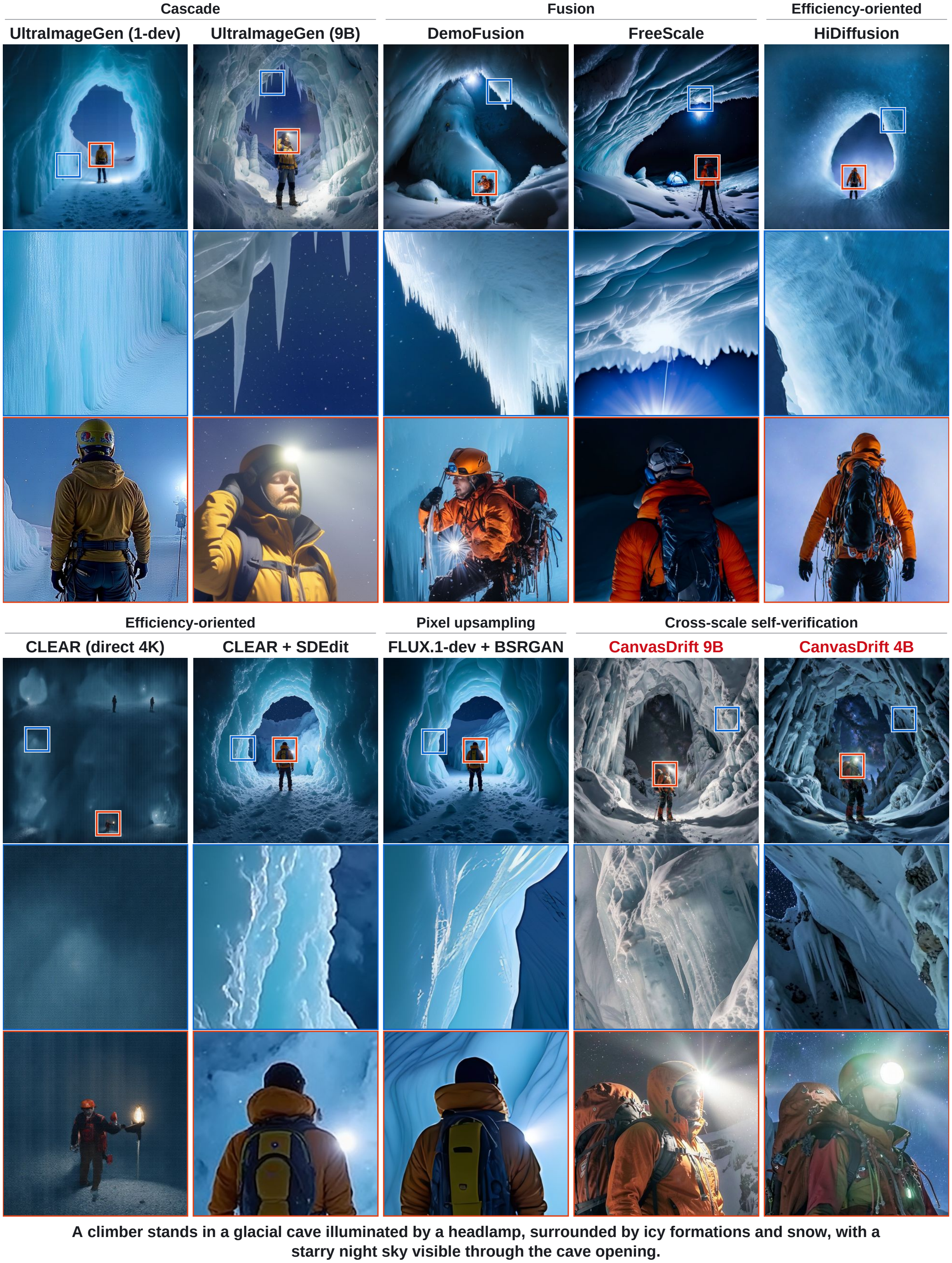}
\caption{\textbf{System-level comparison, ice cave (2/2).} Systems 11--20.}
\label{fig:app_system_cave_b}
\end{figure*}

\clearpage
\subsection{Power Spectra}
\label{app:spectral}
\begin{figure*}[t]
\centering
\includegraphics[width=\textwidth]{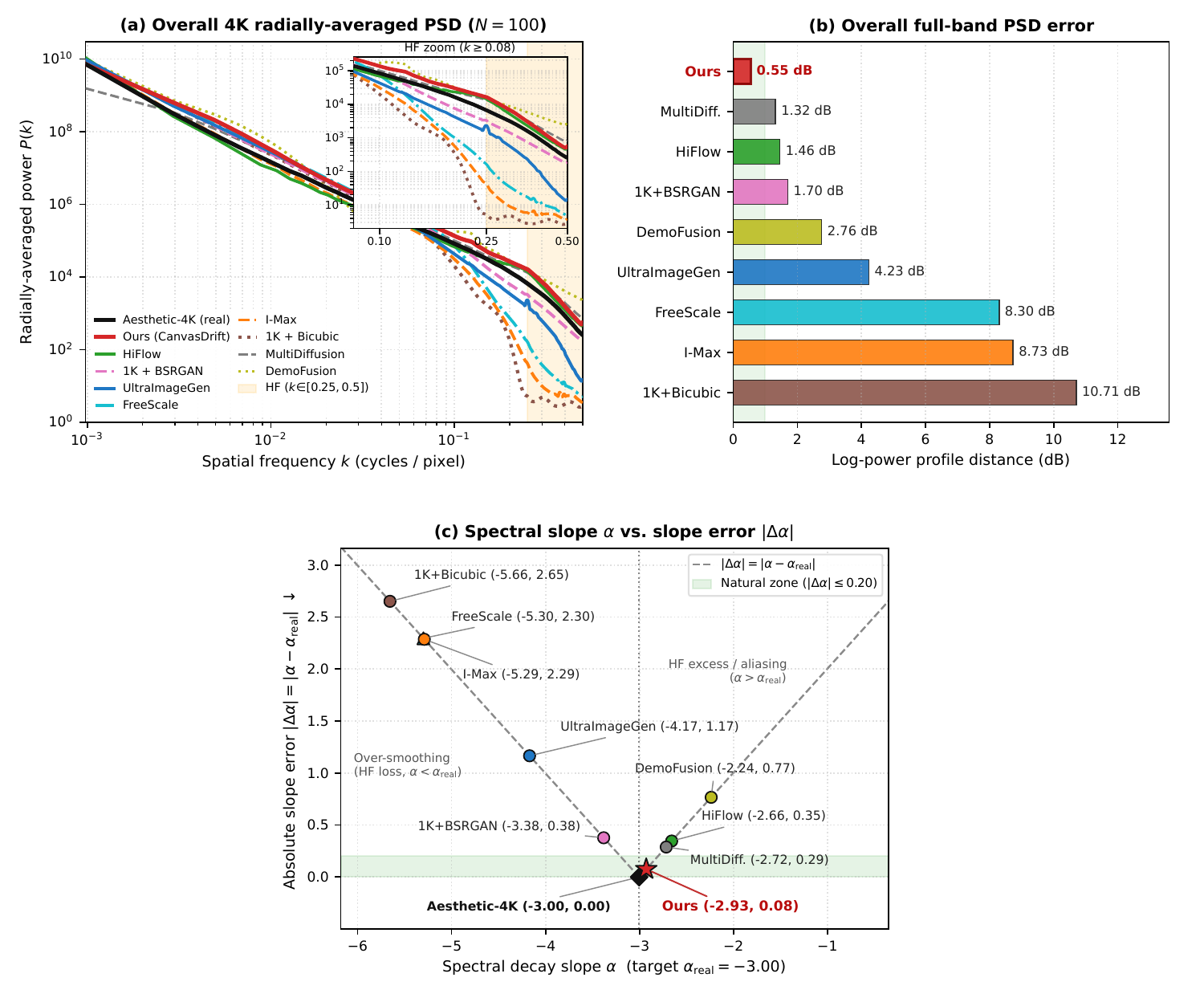}
\caption{\textbf{Power spectra on FLUX.2-klein-4B.} (a) Radially averaged power spectra, with the high-frequency range enlarged. (b) Log-power profile distance to real Aesthetic-4K images. (c) Slope $\alpha$ and its error $|\Delta\alpha|$, as in the main text.}
\label{fig:app_spectra}
\end{figure*}

For each $4096\times4096$ image, we take the luminance, remove its mean, apply a Hann window, and average the Fourier power over all orientations to obtain $P(k)$ at spatial frequency $k$ in cycles per pixel. The slope $\alpha$ reported in the main text is the least-squares fit of $\log P(k)$ against $\log k$ over $k\in[0.02,0.50]$, and real Aesthetic-4K images give $\alpha_{\mathrm{real}}=-3.00$. \Cref{fig:app_spectra} shows the full spectra averaged over 100 images per method. Besides the slope, we report the distance between the log-power profile of a method and that of real images, measured as their root-mean-square difference in dB after the constant offset is removed. CanvasDrift follows the real spectrum most closely over the whole frequency range, with a distance of 0.55\,dB; the next closest method, MultiDiffusion, reaches 1.32\,dB.

\subsection{Quantitative Component Ablation}
\label{app:component_ablation}
We evaluate the variants of Fig.~6 of the main paper on 100 Aesthetic-4K prompts. Every variant generates one $4096\times4096$ image per prompt with the same seed, and the native $1024\times1024$ image of the generator with the same prompt and seed serves as the reference.

An image is marked as having a \emph{structural error} if it contains content that is absent from the reference:
\begin{itemize}
 \item a duplicated subject: a salient person or object appears more often than in the reference;
 \item a ghost contour: a translucent copy of an outline appears beside a subject.
\end{itemize}
Differences in fine detail, which the reference cannot show, are not counted. An image is counted once however many errors it contains. Every image is compared with its reference under anonymous labels, and every suspected error is confirmed on the full-resolution image. The reported rate of a variant is the number of its marked images divided by 100 (\cref{tab:app_component_ablation}).

\begin{table}[h]
\centering
\caption{\textbf{Component ablation.} Share of images with a duplicated subject or a ghost contour that is absent from the native 1K image, over 100 prompts.}
\label{tab:app_component_ablation}
\small
\setlength{\tabcolsep}{8pt}
\begin{tabular}{lc}
\toprule
Variant & Structural errors (\%) $\downarrow$ \\
\midrule
w/o verification & 71 \\
Raw test only & 27 \\
w/o drift & 7 \\
Averaging & 3 \\
\midrule
Full (direct) & \underline{1} \\
Full (progressive) & \textbf{0} \\
\bottomrule
\end{tabular}
\end{table}

Verification has the largest effect: without it, 71\% of the images contain a structural error, compared with 1\% for the full model. The raw test alone lowers the rate to 27\%, and the centered test removes most of the remaining errors. Without drift, the rate rises to 7\%. Averaging introduces few structural errors, but it mixes smooth coarse predictions into the fine target and loses detail (Fig.~6 of the main paper, D1), which this count does not capture. The full model is nearly free of structural errors when sampling directly at 4K, and with progressive generation none of the 100 images contains one. Together with its lower cost, this is why we use progressive generation by default.

\subsection{Judge Feature Depth}
\label{app:judge_feature_depth}

\noindent\textbf{Edits.}
We start from native $1024\times1024$ images of FLUX.2-klein-4B and edit a region of each image in two ways. A structural edit inserts an object or shifts the local layout. An appearance edit changes brightness, color, or texture, blurs the region, or shifts it by a few pixels. Each structural edit is paired with an appearance edit that uses the same region mask and the same magnitude, measured as the RMS change of RGB values.

\vspace{2mm}
\noindent\textbf{Feature response.}
The original and the edited images are encoded by the VAE and probed as in \cref{app:verification}, with the same prompt, probe noise, and probe time. D$k$ denotes the output of the $(k{+}1)$-th double-stream block, and S$k$ the output of the $(k{+}1)$-th single-stream block after all double-stream blocks. For a layer, let $f$ and $f^{\mathrm{ref}}$ be the cell features of the edited and the original image, and $m$ the mean of $f^{\mathrm{ref}}$ over all cells. The response to an edit is the centered feature change inside the edited region,
\begin{equation}
 d=\frac{\sum_u\omega(u)\bigl[1-\cos\bigl(f(u)-m,\ f^{\mathrm{ref}}(u)-m\bigr)\bigr]}{\sum_u\omega(u)},
 \label{eq:app_judge_depth}
\end{equation}
where $\omega$ is the region mask pooled to the feature grid.

\vspace{2mm}
\noindent\textbf{Matching and score.}
The two edits of a pair are matched in one of two ways. In the RGB-matched setting, they have the same RMS change in pixels. In the equal-latent setting, the two latent perturbations are rescaled to the same mean squared norm, so that the generator receives inputs that differ from the original by the same amount. For each layer, the pairs of each source image are grouped by edited region and target magnitude. Within each group, we compute the percentage of pairs in which the structural edit has the larger response, counting ties as one half. The score is the average over the groups of a source image, then averaged over the source images, each with equal weight.

\vspace{2mm}
\noindent\textbf{Cost.}
The time covers the two truncated forward passes of a verification, together with pooling and normalization, in bf16 with batch size one, and is the median of repeated runs after warm-up.

\begin{figure*}[p]
\centering
\includegraphics[width=\textwidth,height=.88\textheight,keepaspectratio]{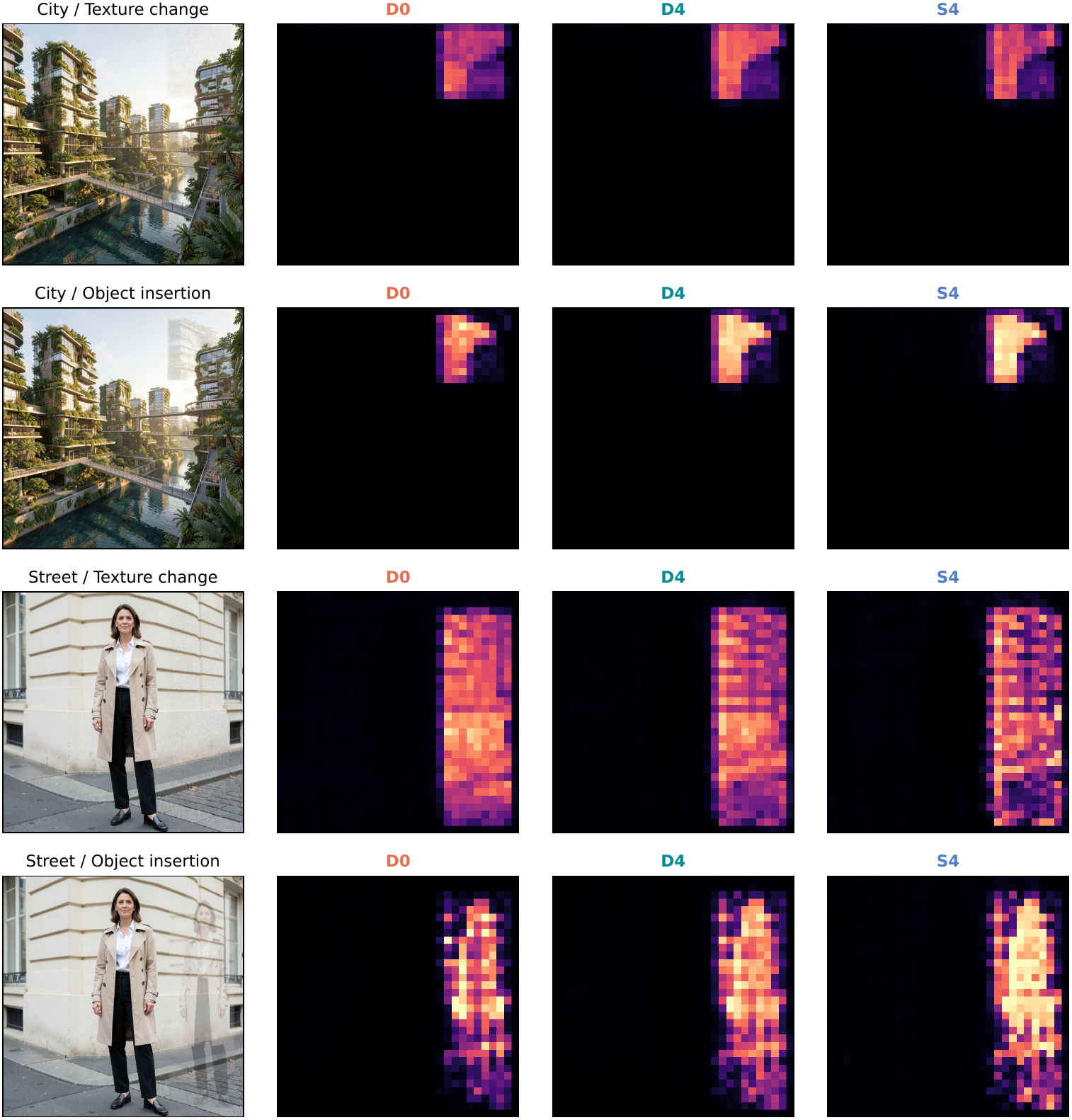}
\caption{\textbf{Feature response at different depths.} One minus the centered cosine similarity for a texture change and an inserted structure in the same region, at layers D0, D4, and S4. The maps share the display range $[0,1]$.}
\label{fig:app_judge_depth}
\end{figure*}

\clearpage
\newcommand{\suppgallerypage}[3]{%
  \begin{figure*}[p]
    \centering
    \includegraphics[page=#1,width=\textwidth]{figures/more_results_4k.pdf}
    \caption{\textbf{Additional 4K results (#1/4).} #2}
    \label{#3}
  \end{figure*}%
}
\begin{figure*}[p]
\begin{minipage}{\textwidth}
\subsection{More 4K Results}
\label{app:more_results_4k}
\Cref{fig:app_more_results_scenes,fig:app_more_results_architecture,fig:app_more_results_fantasy,fig:app_more_results_portraits} show 16 images generated by CanvasDrift with FLUX.2-klein-4B and the progressive schedule of Sec.~3.4 of the main paper. Each inset magnifies the marked region by at least $4\times$ relative to the overview.
\end{minipage}
\par\medskip
\centering
\includegraphics[page=1,width=\textwidth]{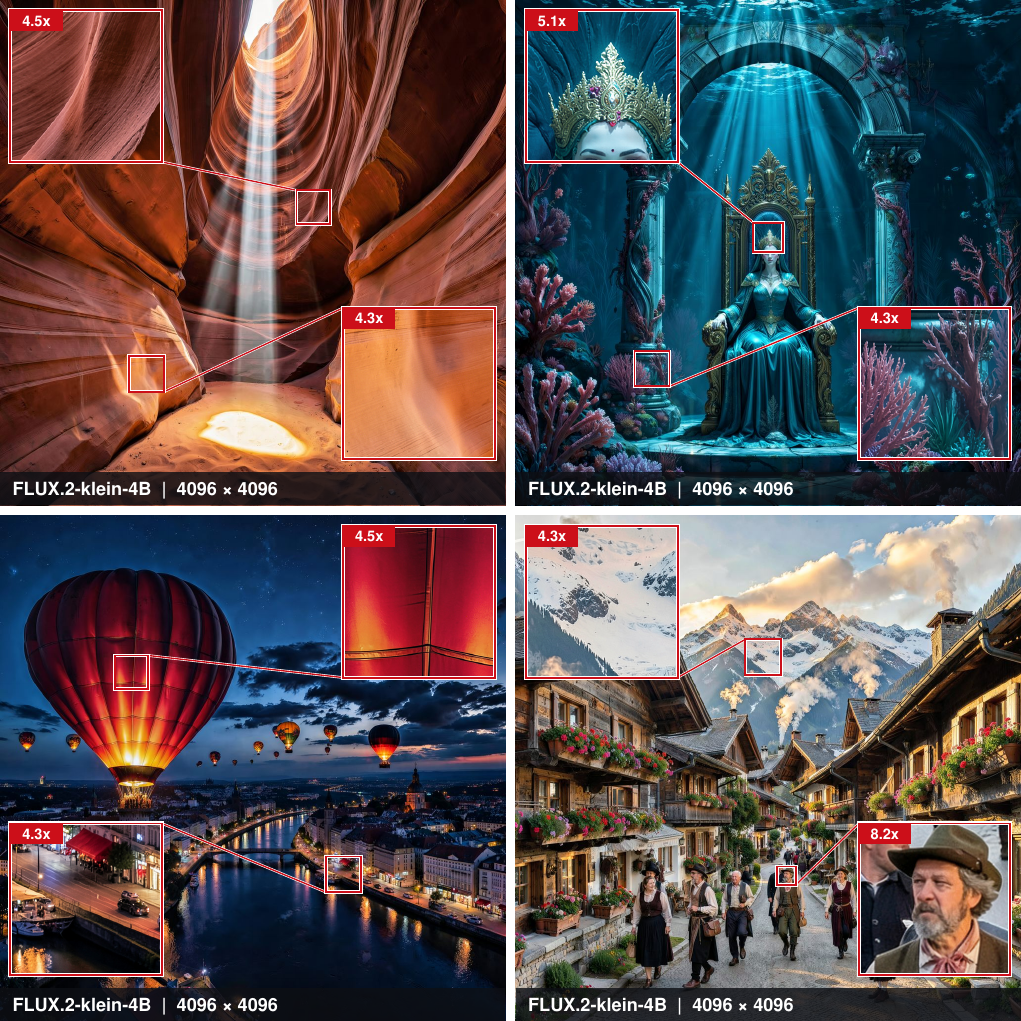}
\caption{\textbf{Additional 4K results (1/4).} Scenes and architecture.}
\label{fig:app_more_results_scenes}
\end{figure*}
\suppgallerypage{2}{Fantasy architecture and science fiction.}{fig:app_more_results_architecture}
\suppgallerypage{3}{Fantasy and science fiction.}{fig:app_more_results_fantasy}
\suppgallerypage{4}{Photographic and stylized portraits.}{fig:app_more_results_portraits}

\clearpage
\section{Baseline Configurations}
\label{app:baselines}

\noindent\textbf{Method-level comparison.}
All methods in Tab.~1 of the main paper run on the same frozen FLUX.2-klein-4B with its four-step schedule and generate at $4096\times4096$. Methods released for other backbones are ported to FLUX.2-klein-4B with their original design kept; \cref{tab:app_baselines} lists the settings.

\begin{table}[t]
\centering
\caption{\textbf{Baseline settings on FLUX.2-klein-4B.} Steps are listed per stage, from the lowest resolution to 4K.}
\label{tab:app_baselines}
\small
\setlength{\tabcolsep}{4pt}
\begin{tabular}{lll}
\toprule
Method & Steps & Setting \\
\midrule
I-Max & $4{+}4$ & $1\mathrm K\!\to\!4\mathrm K$ \\
HiFlow & $4{+}3{+}3$ & $1\mathrm K\!\to\!2\mathrm K\!\to\!4\mathrm K$ \\
UltraImageGen & $4{+}4$ & rank-16 LoRA, 1K guidance \\
MultiDiffusion & $4$ & 1024-pixel windows, stride 256 \\
DemoFusion & $4$ & 1024-pixel windows, stride 512 \\
FreeScale & $4{+}3{+}3$ & $1\mathrm K\!\to\!2\mathrm K\!\to\!4\mathrm K$ \\
1K + bicubic & $4$ & bicubic interpolation, $4\times$ \\
1K + BSRGAN & $4$ & pretrained BSRGAN, $4\times$ \\
\midrule
CanvasDrift & $4$ & $\rho=48$, $\lambda=0.5$ \\
\bottomrule
\end{tabular}
\end{table}

UltraImageGen requires a trained adapter, for which we train a LoRA on FLUX.2-klein-4B; all other methods are training-free. FreeScale was designed for a UNet, and its port keeps the scale-fusion attention and omits the components that act on UNet features.

\vspace{2mm}
\noindent\textbf{System-level comparison.}
Every system in Tab.~2 of the main paper uses its released checkpoint with the default settings of its official implementation, at the step count listed in the table. For cascade systems this count refers to the first stage; the later stages follow the defaults of each method. FLUX 3 Image Klein is the open-weight distilled model and generates at 4K directly with its official prompt upsampler. CLEAR appears twice: applied directly at 4K, and combined with SDEdit as its authors recommend for high resolutions. FLUX.1-dev + BSRGAN generates a 1K image and enlarges it $4\times$.

\section{Method Details}
\label{app:implementation}

\subsection{Guidance and Trajectory Updates}
\label{app:guidance}

\noindent\textbf{Guidance.}
The purpose of guidance is to tell a fine scale where its details belong before it generates them. Consider a face. The 1K scale sees the whole face and can settle which way the head turns, where the eyes are, and where the shadows fall. The 4K scale can render eyelashes and skin texture, but its local attention covers a much smaller part of the scene. If its noisy input already hints at a misplaced eye, the model may render that wrong position in sharp detail.

Before the 4K scale is predicted, we therefore compare its current estimate, reduced to 2K, with its 2K parent. Where the two already agree, the guidance is small. Where they disagree on the position of an eye or the shape of a shadow, the difference is lifted back and added to the noisy 4K input, so that the model starts from a state that better matches the overall composition.

Formally, besides its noisy state $x_l$ at model time $s_l$, every scale keeps the clean estimate $\bar q_l$ it accepted in the previous step, so that $x_l=(1-s_l)\,\bar q_l+s_l\,n_l$ with a noise residual $n_l$. The disagreement with the accepted parent is measured at the parent's resolution and lifted back:
\begin{equation}
 g_l=\mathcal R_{l+1\to l}\bigl(\widetilde q_{l+1}-\mathcal P\bar q_l\bigr),
 \label{eq:app_guidance}
\end{equation}
where $\mathcal P$ averages non-overlapping $2\times2$ blocks of the packed token grid and $\mathcal R_{l+1\to l}$ is the nearest-neighbor lift used in Eq.~(5) of the main paper. Because $\bar q_l$ is smoothed by block averaging before the difference is taken, $g_l$ carries only what the parent can resolve, namely layout and low-frequency appearance, and cannot erase the finer content of $\bar q_l$. It is added to the clean part of the state while the noise residual is kept:
\begin{equation}
 \widehat x_l=(1-s_l)\,(\bar q_l+\lambda g_l)+s_l\,n_l
            =x_l+\lambda(1-s_l)\,g_l.
 \label{eq:app_guided_input}
\end{equation}
At pure noise, $s_l=1$ and there is no estimate to correct, so the guidance vanishes; it strengthens as the estimate becomes reliable. We use $\lambda=0.5$ in all experiments. The coarsest scale has no parent and is predicted from $x_L$ directly.

\vspace{2mm}
\noindent\textbf{Trajectory update.}
Guidance changes only the input from which a scale is predicted. The model then produces the proposal $q_l$ of Eq.~(3) of the main paper from $\widehat x_l$, and verification and repair turn it into $\widetilde q_l$ (Sec.~3.3 of the main paper). The scale finally moves toward this repaired estimate, exactly as an ordinary sampling step would. With $s_l'$ denoting its model time at the next step,
\begin{equation}
 x_l\leftarrow\frac{s_l'}{s_l}\,x_l+\Bigl(1-\frac{s_l'}{s_l}\Bigr)\widetilde q_l,\qquad
 \bar q_l\leftarrow\widetilde q_l.
 \label{eq:app_trajectory}
\end{equation}
In the face example, the 4K scale thus carries its own eyelashes and skin texture from step to step, while the shared canvas is updated only once per step by the drift of Eq.~(7) of the main paper.

\subsection{Similarity Tests}
\label{app:verification}

\noindent\textbf{Feature probe.}
The fine proposal $q_l$ and its accepted parent $\widetilde q_{l+1}$ are reduced to the native resolution by block averaging on the packed token grid. Each is perturbed to a probe time $\tau_p=0.2$ with the same fixed noise $\xi$ and passed through the frozen generator up to its fifth double-stream block $h_\theta$:
\begin{equation}
 \phi(q)=\operatorname{pool}\Bigl[h_\theta\bigl((1-\tau_p)\,q+\tau_p\,\xi,\ \tau_p,\ y\bigr)\Bigr],
 \label{eq:app_probe}
\end{equation}
where pooling averages each $2\times2$ group of tokens into a cell and normalizes it to unit length. We write $f_l=\phi(q_l)$ and $f_l^{\mathrm{ref}}=\phi(\widetilde q_{l+1})$.

\vspace{2mm}
\noindent\textbf{Two similarity tests.}
With $m_l$ denoting the mean of $f_l^{\mathrm{ref}}$ over all cells, the two similarities in Eq.~(4) of the main paper are
\begin{equation}
\begin{aligned}
 c_l^{\mathrm{raw}}(u)&=\bigl\langle f_l(u),\,f_l^{\mathrm{ref}}(u)\bigr\rangle,\\
 c_l^{\mathrm{ctr}}(u)&=
 \frac{\bigl\langle f_l(u)-m_l,\ f_l^{\mathrm{ref}}(u)-m_l\bigr\rangle}
      {\bigl\|f_l(u)-m_l\bigr\|_2\,\bigl\|f_l^{\mathrm{ref}}(u)-m_l\bigr\|_2}.
\end{aligned}
 \label{eq:app_cosines}
\end{equation}
The raw test detects gross disagreement, such as a building where the parent shows sky. It can miss an added object in an otherwise identical scene: every cell carries a large component shared across the image, which encodes the prompt and the overall style and keeps the raw similarity high. Suppose the fine proposal adds a second pedestrian to an empty street. The cell and its parent cell both contain the shared component and pass the raw test; after $m_l$ is subtracted, what remains is what distinguishes each cell from the rest of the scene, and the pedestrian and the pavement point in different directions.

\vspace{2mm}
\noindent\textbf{Choosing the thresholds.}
We first run the generator without rejection and record both similarities in the steps where verification is applied, excluding the last step. Starting from their mean, we adjust $\kappa_{\mathrm{raw}}$ and $\kappa_{\mathrm{ctr}}$ on these steps, and then fix them for all prompts. Empirically, by the last step the global structure established in the earlier steps is already stable, and these thresholds no longer reject any cell at the target resolution; we therefore skip verification in the last step (Sec.~3.4 of the main paper).

\subsection{Drift Operators and Scale Weights}
\label{app:drift}

\noindent\textbf{Operators.}
The drift moves content between the canvas and a coarser scale in both directions: $\Ds_l$ reduces the canvas, or a movement of the canvas, to scale $l$, and $\Us_l$ lifts a coarse correction back. Both combine a resampling by the factor $a_l$ with a Gaussian filter $G_l$:
\begin{equation}
 \Ds_l=\mathrm{Avg}_{a_l}\,G_l,\qquad
 \Us_l=G_l\,\mathrm{NN}_{a_l},
 \label{eq:app_operators}
\end{equation}
where, for $l>0$, $\mathrm{Avg}_{a_l}$ averages $a_l\times a_l$ blocks and $\mathrm{NN}_{a_l}$ repeats each value over an $a_l\times a_l$ block. At $l=0$, both $\Ds_0$ and $\Us_0$ are the identity. The Gaussian filter acts on the unpacked VAE latent grid, with standard deviation $a_l/2$ measured in fine-grid latent pixels. The smoothed correction primarily affects low-frequency content.

\vspace{2mm}
\noindent\textbf{Scale weights.}
The coefficient $\gamma_l$ in Eq.~(7) of the main paper scales the lifted correction. Setting $\gamma_l=1$ applies the full lifted correction, and setting it to zero skips that scale. We derive it from a nonnegative strength $\alpha_l$ assigned to every scale:
\begin{equation}
 \gamma_l=\frac{\alpha_l}{\sum_{j=0}^{l}\alpha_j},
 \label{eq:app_gamma}
\end{equation}
so that each scale is weighed against all finer scales that have already contributed. We set $\alpha_l=0.05$ for every coarse scale. The strength of the finest scale grows over the steps that follow the first, $\alpha_0=0.3$, $0.65$, and $1.0$, since fine proposals become more reliable as denoising proceeds. The resulting $\gamma_l$ stays below $0.15$ throughout: the coarse scales adjust layout and low-frequency appearance gently, and accepted detail is left to the fine scale.

\subsection{Progressive Generation}
\label{app:progressive}

\noindent\textbf{Schedule.}
The canvas follows $1\mathrm K\!\to\!2\mathrm K\!\to\!4\mathrm K\!\to\!4\mathrm K$ over the four steps of the generator, and the canvas resolution is always the finest scale. The first step is an ordinary 1K prediction with a single scale. The second step uses the scales 2K and 1K, and the last two use 4K, 2K, and 1K. Scales that already exist keep their own states when the canvas grows. A state belongs to an absolute resolution rather than to a scale index: when the canvas grows from 2K to 4K, the 1K scale moves from $l=1$ to $l=2$ but remains the same trajectory. The model time of a scale follows from how its state is formed. The time $s_l$ of Sec.~3.2 of the main paper holds for a state obtained by pooling the canvas, whose noise the pooling reduces. In this schedule, every coarse scale is instead an earlier canvas that carries its own unit-variance noise, so it continues at the shared time $t$.

\vspace{2mm}
\noindent\textbf{Entering a new resolution.}
A transition takes place between two steps and keeps the current time $t$. The last prediction on the canvas is split into its clean and noise estimates, and the two are treated differently. The clean estimate is lifted with the same $\mathcal R$ as in Eq.~(5) of the main paper. The noise estimate is repeated over each $2\times2$ block and divided by $2$, and a Gaussian residual is added, obtained from independent standard Gaussian noise by subtracting its block mean. The block average of the lifted noise is thus half the coarse noise estimate, matching the relation between pooled and unpooled noise in Sec.~3.1 of the main paper. If the coarse estimate is white noise of unit variance, the lifted noise has unit variance at every token. Recombining the two at time $t$ gives the new canvas, which therefore has the signal-to-noise ratio of the current step. The new scale starts from this canvas with the lifted clean estimate as its $\bar q_0$, and guidance, verification, and drift proceed as before.